# Transformer Accelerated Smoothed Particle Hydrodynamics for Friction Extrusion

*Shadab A. Shaikh[1,*], Lei Li[1], Xi Tan[1], Ayoub Soulami[1, *]*

*[1]Pacific Northwest National Laboratory, Energy and Environment Directorate, 902 Battelle Boulevard, Richland WA, 99354.*

**Corresponding Authors: ayoub.soulami@pnnl.gov. shadabanwar.shaikh@pnnl.gov*

## Abstract:

Smoothed particle hydrodynamics (SPH) is a meshfree particle-based Lagrangian method well-suited for simulating friction extrusion (FE), which is a solid-state process involving large plastic deformation, complex material flow and strong thermomechanical physics. However, a high-fidelity SPH simulation of FE requires large particle counts and takes many hours even on high-performance computing platforms, which impedes the systematic exploration of processing parameters (e.g., feed rate and tool rotation speed) that process optimization requires. In this work, SPH simulations of FE of 14YWT oxide-dispersion-strengthened steel were performed for twelve combinations of feed rate and tool rotational speed. The resulting Lagrangian particle data were interpolated onto a fixed Eulerian grid. A latent-space surrogate model comprising a convolutional autoencoder (CAE) and a transformer decoder was developed and trained across the simulated FE process conditions. The CAE compressed each state into a compact latent representation, and the transformer, conditioned on feed rate and tool rotational speed, advanced that representation in time. Initialized with twenty solver generated states, the model predicted the remainder of states auto-regressively. On two conditions withheld entirely from training, the relative $L_1$ error over the rollout was 6.5 ± 5.7 and 7.1 ± 2.8% for temperature, 5.7 ± 2.2 and 6.8 ± 2.7% for von Mises stress and 34.5 ± 16.3 and 36.9 ± 10.0% for effective plastic strain, given as the mean and standard deviation over the predicted snapshots. The surrogate, running on a workstation with an Intel Core Ultra 7 165H processor with 16 physical cores and no accelerator, achieved time savings of 95.6% and 94.2% and speed-ups of 22.9 and 17.2 times, respectively, compared with the GPU-accelerated SPH solver running on single NVIDIA H100 GPU and single CPU.

## 1. Introduction

Smoothed Particle Hydrodynamics (SPH) is a fully Lagrangian, meshfree method suitable for simulating large deformations, fluid-structure interaction and moving boundaries [1], [2]. In contrast to mesh-based approaches, under these conditions are susceptible to element distortion and tangling and require explicit tracking of evolving interfaces. SPH discretizes the continuum into moving interpolation points, referred to as particles, which carry the field variables through the domain and eliminate the need for remeshing, or interface reconstruction [2]. These capabilities have led to its adoption for simulating solid-phase processing techniques such as Friction Stir

Processing (FSP) and Friction Extrusion (FE) [3], [4], the latter of which is the subject of the present work. In FE, a rotating die is forced against a stationary billet, and frictional heating and severe shear soften the material and drive it through a shaped orifice to form bar, wire or tube. The extreme plastic deformation, the evolving free surface at the extrudate and the changing contact conditions at the die and workpiece interface make this process demanding to simulate, such that the meshfree formulation has been preferred to mesh-based alternatives [3].

These advantages, however, come at considerable computational expense, which arises directly from the particle description on which the method rests. A high-fidelity SPH simulation may require large particle counts, fine resolution and small timesteps to accurately model a process. For example, a single FE simulation may involve millions of particles, and require substantial time on high-performance computing hardware. Owing to this, a systematic exploration of the parameter space remains prohibitively expensive. Data-driven approaches have therefore been pursued as a complementary approach, returning approximate predictions at a small fraction of the cost of direct numerical solutions. Within SPH, machine learning has been applied to individual components of the method, including the computation of the pairwise particle forces [5], the constitutive closure for viscoelastic fluids [6] and the selection of the smoothing kernel [7], and reduced Lagrangian models of turbulence were learned with in the SPH framework by Woodward et al. [8] and in a different arrangement an artificial neural network was fitted to the output of incompressible SPH simulations to predict averaged transport quantities [9]. Physics-informed and differentiable formulations further allow such components to be fitted within the solver rather than alongside it [10], [11]. Surrogates for the simulation have been constructed in the particle description, in which a graph network advances the particle set directly [12], [13], and extended to a transformer acting over particle neighborhoods [14]. Such models accumulate errors over long auto-regressive rollouts, which in the particle description manifests as clustering and instability, and corrections to such approaches were introduced by Toshev et al. [15] to suppress it. The cost of advancing a single step in these formulation’s scales with the particle count, as it does in the solver itself.

In the context of data driven approaches for solid-phase processing, process parameters have been linked to the mechanical and microstructural response of friction stir processed alloys [16] , to the tensile strength and fracture load of welded joints [17] , and to the peak temperature attained in additive friction stir deposition [18]. Zhu et al. [19] employed Bayesian calibration to correct a physics-based thermal model against in-situ measurement. Physics-informed formulations have been used to predict temperature evolution during solid phase processing [20]. Thermal fields in friction stir welding were modelled with a convolutional network [21], and Cao et al. [22] combined reduced-order computation with machine learning for a friction stir welding model. In earlier work by the authors, residual stress distributions in friction stir processed parts were generated from sparse data [23].

An alternative approach within surrogate modeling is to a learn latent representation and to advance the dynamics in the latent space. Geneva and Zabaras [24] projected dynamical systems into a vector representation through Koopman based embeddings and predicted the evolution of that representation with a transformer. A similar strategy has been undertaken in the fluid domain, where a convolutional autoencoder was paired with a recurrent network that forecast the latent vector, from which the full field was subsequently reconstructed [25], and where Solera-Rico et al. [26] replaced the recurrent component with a transformer acting on the latent sequence. Similar studies have been taken up in the materials community, by Fernandez-Zelaia et al. [27] for the spatiotemporal thermal signatures of additive manufacturing, combining reduced-order physics models with a transformer, and by Gao et al. [28], who applied time-series transformers to the evolution of polycrystalline microstructure. This surrogate modeling technique is equally suited to SPH, which generates high-dimensional spatio-temporal data in which the behavior at a given instant arises from local interactions between neighboring particles, while the trajectory carries long-range dependence on the earlier history. A surrogate for such data must reduce the particle information to a lower-dimensional representation and, within it, learn both the short-term.

In the present work, a similar surrogate model is developed to link the process parameters and a short sequence of early states, to the subsequent evolution of the thermo-mechanical fields. SPH simulations of FE were performed using different combinations of feed rate and tool rotation speed. The particle output was interpolated onto a grid fixed in space, converting the Lagrangian description to an Eulerian one [29], [30], which supplied the fixed-shape input required by the architecture. A convolutional autoencoder was trained to represent each state as a compact latent embedding, and a transformer decoder, conditioned on the two parameters, was trained to advance that embedding in time, so that a step was taken in the embedding rather than over the particle set. Seeded on a short sequence of states obtained from the solver and the process parameters, the model generated the remainder of a run auto-regressively without additional inputs, an arrangement that retains the solver while reducing the computation it is required to perform. Similar types of hybrid approaches have been adopted in previous studies [31], [32].

The remainder of the manuscript is organized as follows. Section 2 sets out the methodology, from the SPH model and the interpolation of its output onto a fixed grid to the architecture and its training. Section 3 reports the accuracy of the surrogate on the held-out conditions and the time savings relative to the solver. Section 4 concludes with directions for further work.

# 2. Methodology

The dataset was generated by SPH simulations of friction extrusion and interpolated onto a fixed grid before any model was trained on it. The simulations and the interpolation are described first, followed by the architecture and its training.

## 2.1. SPH model of friction extrusion

FE involves large plastic deformation, material flow around the rotating die and strong thermomechanical coupling, which are better resolved by a meshfree particle-based method such as SPH [3]. The details of the SPH model adopted in this study for generating the dataset are discussed below, beginning with the governing equations, followed by their SPH discretization and then the model set up together with the material parameters and the process conditions simulated.

### *2.1.1. Governing equations*

In a computational solid mechanics (CSM) framework, the SPH governing equations include conservations of mass, momentum, and energy equations given by [2]:

$$\frac{d\rho}{dt} + \nabla \cdot (\rho \boldsymbol{v}) = 0 \tag{1}$$

$$\frac{d\boldsymbol{v}}{dt} - \frac{1}{\rho} \nabla \cdot \boldsymbol{\sigma} = \boldsymbol{f} \tag{2}$$

$$\rho C_p \frac{dT}{dt} - \kappa \nabla^2 T = Q \tag{3}$$

where $\rho$ is the density, $\boldsymbol{v}$ the velocity, $t$ the time, $\boldsymbol{\sigma}$ the Cauchy stress, and $\boldsymbol{f}$ the external force. Symbols $C_p$ and $\kappa$ denote the specific heat and thermal conductivity, respectively; $T$ is the material temperature, and $Q$ a volumetric heat source/sink term. The operators $\nabla \cdot$ and $\nabla^2$ correspond to the divergence and Laplacian operators, respectively. It is noted that thermal expansion forces and body forces are typically neglected in Eq. (2) because their influence on the SPP is negligible.

The tooling (die and container) is assumed rigid, so the $\boldsymbol{f}$ applied on the material arises from contact interaction with the tooling [33] and can be decomposed as:

$$\boldsymbol{f} = \boldsymbol{p} + \boldsymbol{\tau}_s \tag{4}$$

where $\boldsymbol{p}$ and $\boldsymbol{\tau}_s$ are the normal pressure and tangent shear stress at the tooling-material interface. A Coulomb-Tresca friction law [33] is imposed at the tooling-material interface to realize the partial stick-slip contact:

$$\boldsymbol{\tau}_s = \begin{cases} \mu p \dfrac{\Delta \boldsymbol{v}_{slide}}{\|\Delta \boldsymbol{v}_{slide}\|}, \mu p < \|\boldsymbol{\tau}_{lim}\| \\ \boldsymbol{\tau}_{lim}, \mu p \geq \|\boldsymbol{\tau}_{lim}\| \end{cases} \tag{5}$$

where $\mu$ denotes the coefficient of friction, $\Delta \boldsymbol{v}_{slide}$ denotes the relative interfacial sliding velocity, $p$ is the contact pressure magnitude, and $\|\blacksquare\|$ denotes the $\ell^2$-norm operator. The Tresca shear limit $\boldsymbol{\tau}_{lim}$ is defined as:

$$\boldsymbol{\tau}_s = \frac{\sigma_y}{\sqrt{3}} \frac{\Delta \boldsymbol{v}_{slide}}{\|\Delta \boldsymbol{v}_{slide}\|} \tag{6}$$

where $\sigma_y$ is the material flow stress. Model calibration indicates that a constant friction coefficient $\mu = 0.6$ provides the best agreement with experiments and is therefore adopted.

The heat source/sink term $Q$ accounts for heat generated by plastic deformation $q_p$, frictional sliding at the tooling-material interface $q_f$, and heat loss due to convection $q_c$ [34]:

$$Q = q_p + q_f + q_c \tag{7}$$

$$q_p = \eta \int_{\Omega} \boldsymbol{\sigma} : \dot{\boldsymbol{\varepsilon}}_p \, dV \tag{8}$$

$$q_f = \int_{s_{slide}} \boldsymbol{\tau}_s \cdot \Delta \boldsymbol{v}_{slide} \, ds \tag{9}$$

$$q_c = h_c (T - T_{ref}) A_s \tag{10}$$

Here $\Omega$ is the computational domain, $\dot{\boldsymbol{\varepsilon}}_p$ the plastic strain rate, and $\eta$ the Taylor-Quinney coefficient representing the fraction of plastic energy converted into heat. The integral in Eq. (9)

is evaluated over the sliding contact surface $s_{slide}$. In Eq. (10), $h_c$ denotes the convective transfer coefficient, $A_s$ the area of the convective surface, and $T_{ref}$ a reference temperature. A portion of the frictional work in Eq. (9) is heating the material side $(\eta_f q_f)$, while the remainder is deposited in the tooling. Further, the fraction of frictional heat assigned to the material $\eta_f$ is calculated as [34]:

$$\eta_f = \frac{\sqrt{[\![\rho C_p \kappa]\!]_{material}}}{\sqrt{[\![\rho C_p \kappa]\!]_{tooling}} + \sqrt{[\![\rho C_p \kappa]\!]_{material}}} \tag{11}$$

where $[\![\blacksquare]\!]_{material}$ and $[\![\blacksquare]\!]_{tooling}$ denote the products $\rho C_p \kappa$ evaluated for the material and tooling, respectively.

### ***2.1.2. SPH discretization***

In the SPH formulation, any $f(\boldsymbol{x})$ and $\nabla \cdot f(\boldsymbol{x})$ are represented by kernel-weighted integrals [2]:

$$\langle f(\boldsymbol{x}) \rangle = \int_{\Omega} f(\boldsymbol{y})\, W(\boldsymbol{x} - \boldsymbol{y}, h)\, d\boldsymbol{y} \tag{12}$$

$$\langle \nabla \cdot f(\boldsymbol{x}) \rangle = -\int_{\Omega} f(\boldsymbol{y}) \cdot \nabla\, W(\boldsymbol{x} - \boldsymbol{y}, h)\, d\boldsymbol{y} \tag{13}$$

in which $\langle \blacksquare \rangle$ denotes the SPH approximation, $\boldsymbol{y}$ contains the neighboring points around $\boldsymbol{x}$, $W$ is the smoothing kernel with $h$ denoting the smoothing length that controls the interaction radius. A 3-D cubic B-spline kernel [2] is employed:

$$W(R, h) = \frac{3}{2\pi h^3} \times \begin{cases} \dfrac{2}{3} - R^2 + \dfrac{1}{2} R^3, & 0 \leq R < 1, \\ \dfrac{1}{6}(2 - R)^3, & 1 \leq R < 2, \\ 0, & R \geq 2. \end{cases} \tag{14}$$

With the nondimensional distance $R = \|\boldsymbol{x} - \boldsymbol{y}\|/h$. The gradient of the kernel is:

$$\nabla W(R, h) = \frac{3 \nabla R}{2\pi h^3} \times \begin{cases} \dfrac{3}{2} R^2 - 2R, & 0 \leq R < 1, \\ -\dfrac{1}{2}(2 - R)^2, & 1 \leq R < 2, \\ 0, & R \geq 2. \end{cases} \tag{15}$$

The domain $\Omega$ is then represented by a finite set of particles at locations $\boldsymbol{x}_i, i = 1, \ldots, N$. The integral formulations in Eqs. (12)-(13) are replaced by particle summations:

$$\langle f(\boldsymbol{x}_i) \rangle = \sum_{j=1}^{N_i} \frac{m_j}{\rho_j} f(\boldsymbol{x}_j)\, W(\boldsymbol{x}_i - \boldsymbol{y}_j, h) \tag{16}$$

$$\langle \nabla \cdot f(\boldsymbol{x}_i) \rangle = -\sum_{j=1}^{N_i} \frac{m_j}{\rho_j} f(\boldsymbol{x}_j) \cdot \nabla W(\boldsymbol{x}_i - \boldsymbol{y}_j, h) \tag{17}$$

in which $N_i$ is the number of particles within the kernel support of particle $i$, $m_j$ is the mass of particle $j$, and $\rho_j$ is its density. $h = 1.2$ times the initial particle spacing is employed. By inserting the SPH approximations in Eqs. (16) and (17) into the governing Eqs. (1)–(3), one obtains a fully discrete SPH system, which is then solved for the unknown fields at each particle [2].

### *2.1.3. Model setup and parameters*

The SPH method described in the preceding sub-sections was used to simulate a FE process of 14YWT oxide dispersion strengthened (ODS) steel. The model setup is shown in Figure 1(a), where rigid outer and inner containers, a rigid die face and a rigid bottom die, and a deformable SPH billet were considered. A four-scrolled die face shown in Figure 1(b) was used, with inner diameter of 7.7 mm and outer diameter of 25.4 mm. A more detailed description of the model setup can be found in [4], [35], [36]. Both die face and bottom die were rotated and plunged into a deformable SPH billet. A series of SPH simulations were carried out with extrusion speed ranging from 5.08 to 10.16 mm/min and rotational speed ranging from 40 to 100 rpm.

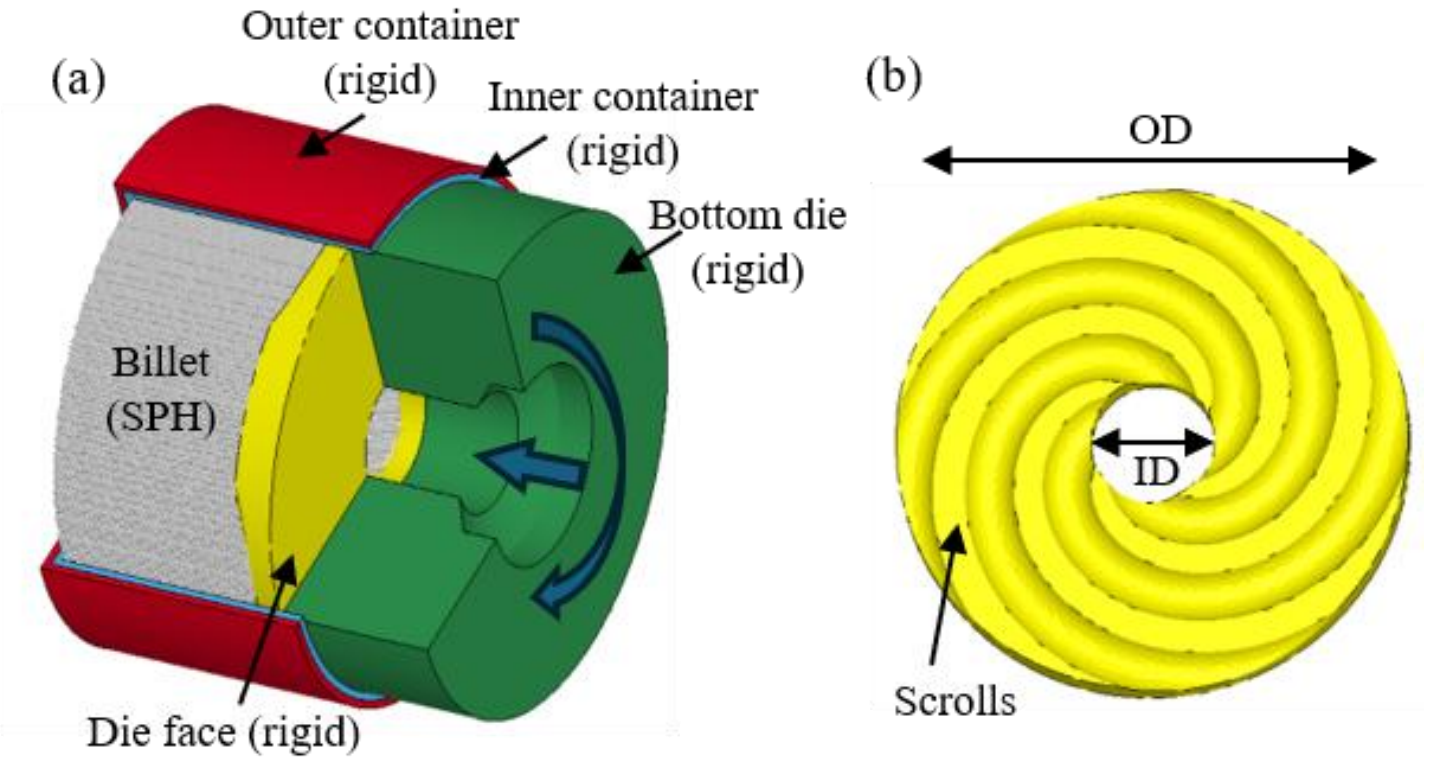

**Figure 1.** (a) SPH model setup for FE of 14YWT ODS steel with (b) scrolled die face.

A thermo-viscoplastic 14YWT ODS steel billet was considered in the FE process, which undergoes plastic deformation if the von Mises stress is larger than the corresponding material flow stress $\sigma_y$, described by the Johnson-Cook (JC) constitutive model [37]:

$$\sigma_y = \left[A + B\left(\varepsilon_p\right)^n\right]\left[1 + C \ln\left(\frac{\dot{\varepsilon}_p}{\dot{\varepsilon}_0}\right)\right]\left[1 - T^{*m}\right] \tag{18}$$

where $A$, $B$, and $n$ are the strain-hardening coefficients. Here $\varepsilon_p = \int_0^t \sqrt{2/3 \dot{\varepsilon}_p : \dot{\varepsilon}_p} dt$ denotes the equivalent plastic strain with $\dot{\varepsilon}_p$ and $\dot{\varepsilon}_0$ denoting the equivalent and reference plastic strain rates, respectively. The parameter $C$ controls the strain-rate hardening, and $m$ controls the thermal softening. The normalized temperature is expressed as $T^* = (T - T_{ref})/(T_m - T_{ref})$, with $T$, $T_m$, and $T_{ref}$ denoting the current, melting, and reference temperatures, respectively. Accordingly, the JC model parameters for 14YWT are recalibrated to reproduce the experimentally measured extrusion forces and temperatures within this lower temperature range; the calibrated values are summarized in Table 1. IN718 was used for the container, the density, specific heat, and thermal conductivity are set to 8.17 $g/cm^3$, 0.435 J/g·°C, and 26 W/m·°C, respectively [38].

**Table 1.** Model parameters and thermophysical properties of 14YWT ODS steel for SPH model

| Property | Symbol | Value | Property | Symbol | Value |
| --- | --- | --- | --- | --- | --- |
| JC model parameters | A (MPa) | 474.69 | Density | $\rho$ (g/cm$^3$) | 7.8e-9 |
| | B (MPa) | 0 | Young’s modulus | $E$ (GPa) | 197 |
| | n | 0 | Poisson’s ratio | $\nu$ | 0.30 |
| | C | 0.022 | Specific heat | $C_p$ (J/g·°C) | 0.14 |
| | m | 0.808 | Thermal conductivity | $\kappa$ (W/m·°C) | 70 |
| | $T_m$ (°C) | 1350 | Taylor-Quinney ratio | $\eta$ | 0.9 |
| | $T_r$ (°C) | 24 | | | |
| | $\dot{\varepsilon}_0$ ($s^{-1}$) | 0.001 | | | |

## 2.2. Interpolation of Lagrangian SPH data onto an Eulerian grid

The architecture outlined in Section 2.3 operates on a fixed size Eulerian grid. The SPH solver, however, produces a Lagrangian description in which the fields are carried on particles that move with the material, so neither the number of particles nor their arrangement is preserved between output states. The particle data were therefore resampled onto a fixed Eulerian grid, which gave every state the same shape and ensured that a given array index referred to a fixed physical location in each state [29], [30].

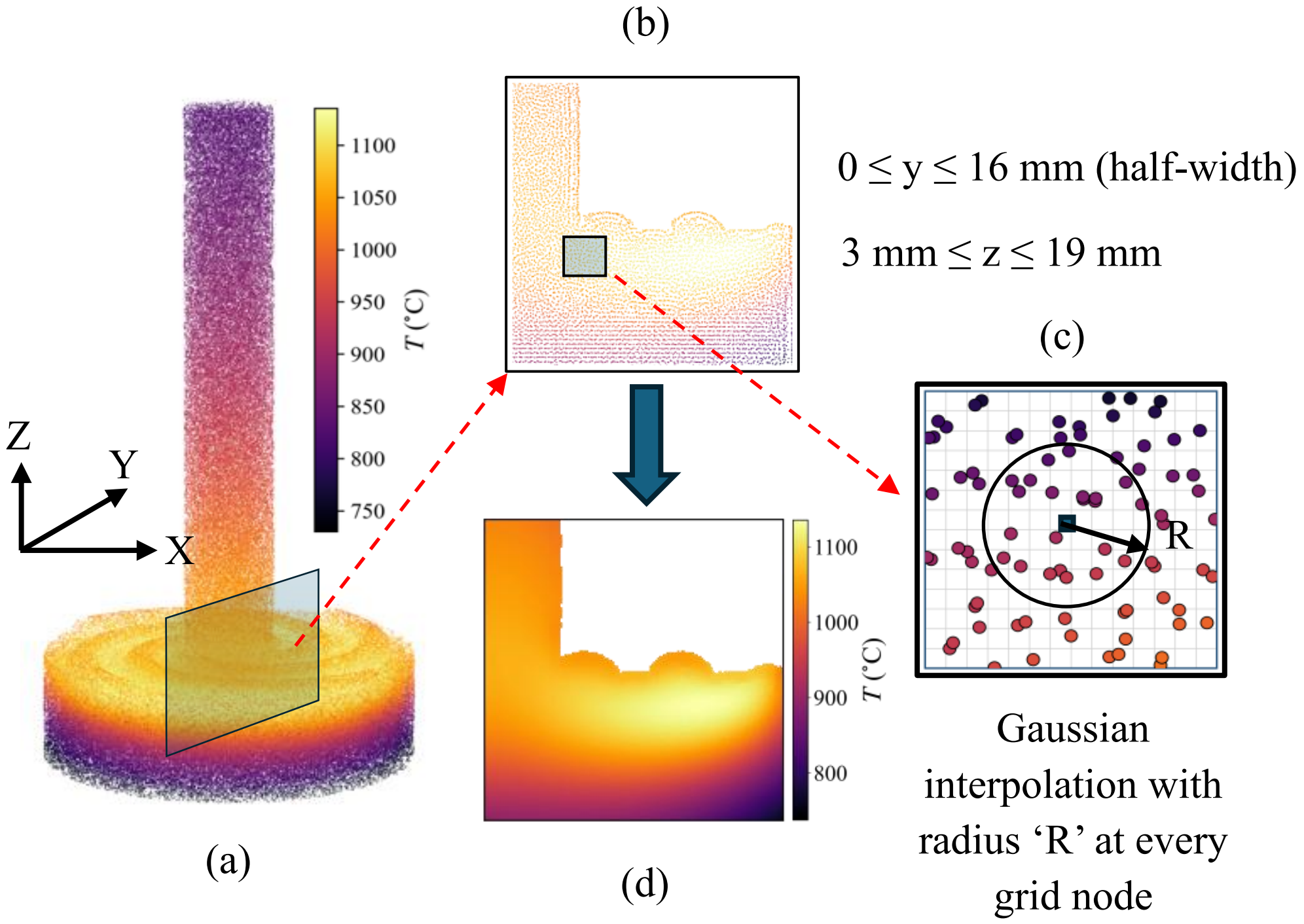

**Figure 2.** Interpolation of the Lagrangian SPH data onto the Eulerian grid, shown for a representative state, (a) the particle data with the sampling plane marked, (b) the plane of size 16 mm by 16 mm oriented along the Y and Z axes and lying within the material, (c) a magnified view of the square grid of 0.1 mm spacing, with the interpolation radius R about a single node, (d) the three interpolated fields stacked as a NumPy array of three channels on the 161 by 161 grid across n time steps.

The resampling was performed in Paraview using Gaussian kernel interpolation [39]. A two-dimensional sampling plane was defined at X = 0 with its normal along the X direction, so that the plane coincided with the central cross-section of the workpiece and contained the thermal and deformation gradients that are conventionally reported for friction extrusion. Owing to the geometrical symmetry of the workpiece, the sampling window on this plane was bound by $0 \leq y \leq 16$ mm across half the width of the workpiece and $3 \leq z \leq 19$ mm along the extrusion direction, which enclosed the shear zone and the extruded material. The window was discretized at a uniform spacing of 0.1 mm in both Y and Z, giving 161 nodes along each direction. At each node, the interpolated value was computed as the normalized Gaussian-weighted mean of particles within the kernel radius ‘R= 0.35 mm. This radius was selected after experimenting with several values to balance adequate local sampling against excessive smoothing of small-scale spatial variations. Normalization ensured that each interpolated value remained within the range of the contributing particle values.

The same plane, window, grid and kernel were applied to every output state of all twelve process conditions, formed by the three feed rates of 5.08, 7.62 and 10.16 mm/min and the four tool rotation speeds of 40, 60, 80 and 100 rpm. Each case comprised approximately 750, 500 and 375 states at feed rates of 5.08, 7.62 and 10.16 mm/min respectively, with a time interval of 0.1 s between consecutive states. Temperature, effective plastic strain and von Mises stress were interpolated independently and stacked as channels, so that each state was represented by an array of shape $3 \times 161 \times 161$. The complete procedure is illustrated in Figure 2.

## 2.3. Architecture

This section describes the CAE architecture used in this study, organized into two sub-sections. First, we delineate the details of the CAE architecture that generates a compact latent representation of each simulated state. Following this, we describe the details of the conditioned transformer decoder that predicts the next state from the preceding snapshots, and explain how the process parameters were supplied to it. Throughout, a simulated state is denoted $\mathbf{X}$ and it consisted of three field channels, temperature, effective plastic strain and von Mises stress, defined on a common $161 \times 161$ grid.

Mathematically, the learning task for this study can be given by,

$$\mathbf{X}_{t+1} = F(\mathbf{X}_{t-S+1:t}, \boldsymbol{\theta}), \tag{19}$$

in which $\mathbf{X}_i$ is the state at step $i$, $S$ denotes the number of preceding states used as input, and $\boldsymbol{\theta} = (v, \omega)$ identifies a case by its feed rate $v$ and rotational speed $\omega$. The objective was therefore to advance the state of the process in time, that is, to predict the next state from the history of the states and from the process condition. Two requirements are carried out by Eq. (19). The prediction had to draw on more than the immediately preceding state, since the state of the material at a given instant carries the accumulated effect of the prior thermal and deformation history, as well as the process condition.

Rather than learn $F$ in the space of Eq. (19), the map was factored into an encoder $\varphi$ that compressed each state, a conditioned transformer decoder $f$ that predicted the next latent state from those preceding it, and a decoder $\psi$ that returned the result to the field representation,

$$\hat{\mathbf{X}}_{t+1} = \psi(f(\varphi(\mathbf{X}_{t-S+1:t}), \boldsymbol{\theta})), \tag{20}$$

in which $\varphi$ acts on each state of the sequence independently. The first factor of Eq. (20) is discussed in Section 2.3.1 and the second part in Section 2.3.2

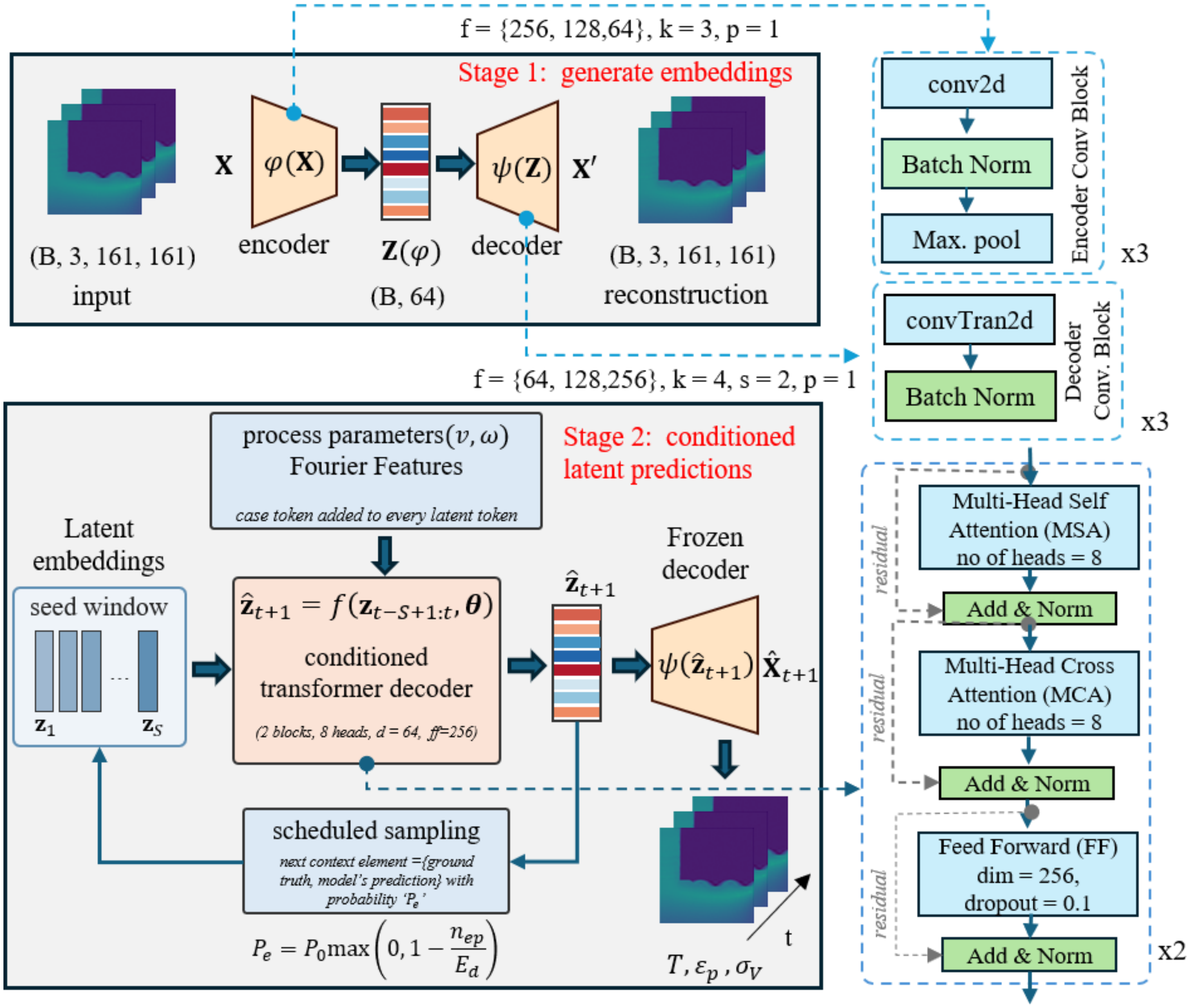

**Figure 3.** Two-stage surrogate architecture, from latent embedding of each state by a convolutional autoencoder, through conditioned prediction of the next embedding by a transformer decoder, to reconstruction of the field.

### *2.3.1. Generate latent embedding*

The role of this stage was to obtain a compact latent representation of each simulation snapshot, loosely drawing motivation from the embedding layer of a large language model [40]. Such a model does not operate on raw text. Each token is first mapped to a dense vector of fixed width, and the transformer then operates on these vectors rather than on the text itself. A similar arrangement was adopted here, with a simulated state playing the role of a token. A single state consisted of three field channels on a $161 \times 161$ grid, or 77,763 values, which is far too large to be advanced directly by a sequence model. A compact representation of each state was therefore learned first, so that the transformer could act on states much as a language model acts on token embeddings.

An encoder $\varphi$ then compressed the scaled state to a 64-dimensional code and a decoder $\psi$ reconstructed it,

$$\mathbf{z} = \varphi(\mathbf{X}) \in \mathbb{R}^d, \qquad \mathbf{X}' = \psi(\mathbf{z}) \in \mathbb{R}^{C \times H \times W}. \tag{21}$$

in which $d = 64$. The two halves of this arrangement were specified as follows. The encoder was built from three convolutional blocks, each comprising a $3 \times 3$ convolution with unit padding, batch normalization, a ReLU nonlinearity and $2 \times 2$ max pooling, with channel widths of 256, 128, and 64. The resulting feature map was flattened and projected to the latent width by a single fully connected layer. The decoder was constructed to mirror this, beginning with a linear expansion from the latent code, followed by three transposed-convolution blocks with channel widths of 64, 128 and 256, a kernel size of 4 and a stride of 2, and concluding with a $3 \times 3$ convolution to three channels and a sigmoid activation that bounds the output to the scaled range.

### *3.3.2 Conditioned latent predictions*

Continuing the analogy of the previous section, a language model predicts the next token from a window of preceding token embeddings[40]. A similar arrangement was adopted here, with the 64-dimensional latent embedding of a simulated state in place of a token embedding, so that the surrogate predicted the next state of the SPH field from a short history of previous states. One difference was essential, a language model is given only the preceding text, whereas the evolution of a friction extrusion depends on the process parameters, so the predictor was additionally conditioned on the feed rate $v$ and the rotational speed $\omega$.

Putting this arrangement in place required the embeddings themselves to be fixed first. Both halves of the trained autoencoder were therefore frozen, and every snapshot of every case was passed once through the encoder, so that each simulation was represented as a sequence of latent embeddings in place of a sequence of states. The task of Eq. (19) thereby reduced to a map from a window of $S$ consecutive embeddings to the one that follows,

$$\hat{\mathbf{z}}_{t+1} = f(\mathbf{z}_{t-S+1:t}, \boldsymbol{\theta}) \in \mathbb{R}^d. \tag{22}$$

The process conditions $\boldsymbol{\theta}$ of Eq. (22) were not supplied to the predictor as a pair of numbers. The two parameters were scaled to the unit interval, giving $\boldsymbol{\theta} \in [0,1]^2$, and were then expanded on a set of sinusoidal basis functions of fixed low frequency and projected to the width of the latent dimension.

$$\gamma(\boldsymbol{\theta}) = [\boldsymbol{\theta}, \{\sin(\pi f_k \boldsymbol{\theta}), \cos(\pi f_k \boldsymbol{\theta})\}_{k=1}^{3}] \in \mathbb{R}^{14}, \tag{23}$$

$$\boldsymbol{e} = \gamma(\boldsymbol{\theta})\boldsymbol{W}_c + \boldsymbol{b}_c \in \mathbb{R}^d \tag{24}$$

with $f_k \in \{0.5, 1.0, 1.5\}$, $\boldsymbol{W}_c \in \mathbb{R}^{14 \times d}$ and $\mathbf{b}_c \in \mathbb{R}^d$. The frequencies were chosen to be non-integer and below two, so that the basis took distinct values at each point of the training grid and varied smoothly between them.

Given a window of $S$ consecutive latent encodings, sinusoidal positional encodings $\mathbf{p}_i \in \mathbb{R}^d$ were added so that order was represented, the case vector was added to every element so that each carried the identity of the condition, and the case vector was additionally prepended as a separate element,

$$\mathbf{u}_{\boldsymbol{i}} = \mathbf{z}_{t-S+i} + \mathbf{p}_i + \boldsymbol{e} \in \mathbb{R}^d, \quad \mathbf{M} = [\mathbf{e}; \mathbf{u}_{\mathbf{1}}, \mathbf{u}_{\mathbf{2}}, \ldots, \mathbf{u}_{\boldsymbol{S}}] \in \mathbb{R}^{(S+1)\times d}, \quad \mathbf{q} = \mathbf{u}_S \in \mathbb{R}^{1\times d} \tag{25}$$

The array $\mathbf{M}$ held the available history together with the process condition, amounting to 21 elements of width 64, and $\mathbf{q}$, the most recent element of the window, was the single element whose successor was sought.

The components of this arrangement were specified as follows. The predictor was built from $L = 2$ transformer decoder layers, each comprising multi-head self-attention, multi-head cross-attention and a position-wise feed-forward network of width 256, with $h = 8$ heads of width $d_k = d/h = 8$, a dropout of 0.1, and a residual connection and layer normalization around each sub-layer, following the standard arrangement of Vaswani et al. [40]. The residual connections retain the query alongside whatever each sub-layer contributes, so that the stack modifies the most recent state rather than replacing it. The cross-attention was the mechanism by which the history entered the prediction, the query being compared against every element of $\mathbf{M}$ and the result being a weighted combination of those elements. For head $i$ in layer $\ell$, the query, the keys and the values were obtained through learned projections,

$$\mathbf{Q}_i = \widehat{\mathbf{q}}^{(\ell)} \mathbf{W}_i^Q, \quad \mathbf{K}_i = \mathbf{M}\mathbf{W}_i^K, \quad \mathbf{V}_i = \mathbf{M}\mathbf{W}_i^V, \tag{26}$$

in which $\widehat{\mathbf{q}}^{(\ell)}$ is the query after the self-attention sub-layer and $\mathbf{W}_i^Q, \mathbf{W}_i^K, \mathbf{W}_i^V \in \mathbb{R}^{d\times d_k}$. The attention weights and the multi-head cross-attention were then given by,

$$\boldsymbol{\alpha}_i^{(\ell)} = \text{softmax}\left(\frac{\mathbf{Q}_i \mathbf{K}_i^T}{\sqrt{d_k}}\right) \in \mathbb{R}^{1\times (S+1)}, \tag{27}$$

$$\text{MCA}\left(\widehat{\mathbf{q}}^{(\ell)}, \mathbf{M}\right) = \text{Concat}\left(\boldsymbol{\alpha}_1^{(\ell)} \mathbf{V}_1, \ldots, \boldsymbol{\alpha}_h^{(\ell)} \mathbf{V}_h\right) \mathbf{W}_M^O, \tag{28}$$

in which $\mathbf{W}_M^O$ is the output projection of the cross-attention sub-layer. Writing $\alpha_{i,j}^{(\ell)}$ for the weight placed by head $i$ on element $j$ of the memory, in layer $\ell$ of the $L$ layers, these weights satisfy,

$$\sum_{j=1}^{S+1} \alpha_{i,j}^{(\ell)} = 1, \tag{29}$$

so that each head formed its own distribution over the 21 elements of $\mathbf{M}$, of which the first is the process condition and the remainder are the twenty preceding states. The self-attention, by contrast, was taken over a sequence of length one, for which the softmax returns unity, so that the sub-layer reduced to a learned linear map,

$$\mathrm{MSA}(\mathbf{q}) = \mathbf{q}\mathbf{W}^{V}\mathbf{W}^{O}, \tag{30}$$

in which $\mathbf{W}^{V}$ and $\mathbf{W}^{O}$ are the value and output projections of that sub-layer. The sub-layers were applied in sequence within each layer,

$$\begin{gathered}
\widehat{\mathbf{q}}^{(\ell)} = \mathrm{LN}\left(\mathbf{q}^{(\ell-1)} + \mathrm{MSA}\left(\mathbf{q}^{(\ell-1)}\right)\right), \\
\widetilde{\mathbf{q}}^{(\ell)} = \mathrm{LN}\left(\widehat{\mathbf{q}}^{(\ell)} + \mathrm{MCA}\left(\widehat{\mathbf{q}}^{(\ell)}, \mathbf{M}\right)\right), \\
\mathbf{q}^{(\ell)} = \mathrm{LN}\left(\widetilde{\mathbf{q}}^{(\ell)} + \mathrm{FFN}\left(\widetilde{\mathbf{q}}^{(\ell)}\right)\right),
\end{gathered} \tag{31}$$

in which LN denotes layer normalization, $\mathbf{q}^{(0)} = \mathbf{q}$, and $\mathrm{FFN}(\mathbf{x}) = \mathrm{ReLU}(\mathbf{x}\mathbf{W}_1 + \mathbf{b}_1)\mathbf{W}_2 + \mathbf{b}_2$ is the feed-forward network. The projections were learned separately in each layer, and their layer index, the bias terms of the attention projections and the dropout were omitted from Eqs. (26) to (31) for brevity. After the final layer a linear map returned the predicted code, which the frozen decoder of Eq. (21) returned to the field representation,

$$\hat{\mathbf{z}}_{t+1} = \mathbf{q}^{(L)}\mathbf{W}_{\text{out}} + \mathbf{b}_{\text{out}} \in \mathbb{R}^{d}, \hat{\mathbf{X}}_{t+1} = \psi(\hat{\mathbf{z}}_{t+1}) \in \mathbb{R}^{C \times H \times W}, \tag{32}$$

in which $\mathbf{q}^{(L)}$ is the output of the final layer and the decoder of Eq. (32) is understood to include the inverse of the standardization. The whole of the dependence on the earlier states of the window was therefore carried by the cross-attention of Eq. (28), since Eq. (30) shows the self-attention to be a linear map on the most recent state alone, whereas the process condition also entered through the query of Eq. (25), and neither the encoder nor the decoder was updated at this stage, so the predictor was required to work within the embedding it had been given rather than adjust it.

## 2.4. Training

The dataset comprised twelve simulations spanning feed rates of 5.08, 7.62 and 10.16 mm/min at rotational speeds of 40, 60, 80 and 100 rpm. Two conditions selected randomly, 7.62 mm/min at 60 rpm and 10.16 mm/min at 80 rpm, were withheld entirely and used only for evaluation, leaving ten conditions for training. All scaling statistics, both for the fields and for the process parameters, were computed on the training conditions alone, so that no information from the held-out cases entered either stage. The surrogate was trained in two stages, the autoencoder first and the predictor subsequently, and in both stages 80% of the available data was used for training and the remaining 20% for validation.

In the first stage the snapshots from the ten training conditions were pooled and divided at random, the division being made over individual snapshots rather than over cases, since the autoencoder operates on states independently and no temporal structure is involved. The objective was the mean squared reconstruction error,

$$\mathcal{L}_{\varphi\psi} = \frac{1}{CHW} \|\psi(\varphi(\mathbf{X})) - \mathbf{X}\|_2^2, \tag{29}$$

evaluated on individual snapshots presented in random order, so that nothing in Eq. (29) relates one snapshot to the next. The parameters were optimized with AdamW at a learning rate of $8.35 \times 10^{-4}$ and a batch size of 32 for a maximum of 1000 epochs, with early stopping on the validation reconstruction error at a patience of 50 epochs.

In the second stage the encoder and the decoder were held fixed and only the predictor was trained. Here the split was made chronologically rather than at random, the earlier $80\%$ of the sequences of each case being used for training and the final 20 % for validation, so that no sequence drawn from after in a simulation could inform the prediction of an earlier one. The objective was a five-step ($K = 5$) unrolled rollout rather than a single step [41], [42],

$$\mathcal{L} = \frac{1}{Kd} \sum_{k=1}^{K} \left\| \hat{\mathbf{z}}_{t+k} - \mathbf{z}_{t+k}^{\text{ref}} \right\|_2^2, \tag{30}$$

in which $\mathbf{z}_{t+k}^{\text{ref}}$ denotes the encoded reference state and $\hat{\mathbf{z}}_{t+k}$ the prediction at the same step. The parameters were optimized with Adam at an initial learning rate of $10^{-4}$, annealed to zero by a cosine schedule over 600 epochs, with a batch size of 16 and gradients clipped at unit norm. Within the rollout of Eq. (30) the probability of appending the reference embedding to the window, in place of the model’s own prediction, decayed linearly with the epoch index $e$,

$$P_e = P_0 \max\left(0,1 - \frac{n_{ep}}{E_d}\right) \tag{31}$$

with $P_0 = 0.5$, $E_d = 150$, so that the model was progressively exposed to its own errors and was trained entirely on its own output, thereafter, following the scheduled sampling of Bengio et al [43]. It is worth emphasizing that the validation criterion was the same five-step rollout evaluated on the model’s own predictions, rather than the single-step error, so that retained model was selected for short-horizon rollout quality rather than for one-step accuracy.

At inference no reference embedding was supplied at any step. The model was seeded with the first twenty encoded states of a held-out condition together with its process parameters, and thereafter every element appended to the window was its own prediction, so that a complete case was generated from twenty states and two scalars. Each predicted embedding was returned to the scale of the encoder output and reconstructed by the frozen decoder. Over the final 450 epochs of training the teacher-forcing probability had decayed to zero, so the predictor was already being fitted without reference embeddings, although over a horizon of five steps rather than a complete case.

# 3. Results and Discussion

This section delineates the findings from this study, grouped into three sub-sections. First, the latent embedding generated for the SPH spatio-temporal fields and the quality of its reconstruction are examined. The full auto-regressive rollout on the held-out cases is then assessed, starting with the field-level accuracy over the complete rollout, followed by the evolution of the material-averaged quantities and the histories recorded at fixed probe locations within the material. Finally, the computational cost of the surrogate is compared against that of direct simulation on GPU.

## 3.1. Latent embeddings of spatio-temporal fields

As discussed in Section 2.3.1, the convolutional autoencoder was trained to generate the latent embedding following the procedure described in Section 2.4. Each simulation carried approximately 770,000 SPH particles, and the interpolation described earlier reduced every state to a 161 by 161 grid holding about 25,000 values for each of the three fields, or 77,763 values in total. The autoencoder compressed each state to 64 dimensions, a reduction of approximately 1215 to 1. Table 2 reports the reconstruction error on the two unseen test cases, and Figure 4 shows the reconstruction quality in panel (a) and the latent embedding in panel (b).

It was observed that temperature and von Mises stress recovered within approximately 3% with corresponding values of mean absolute errors of 8.2 to 10.7 °C and 5.2 to 5.5 MPa. Further, the spread was found to be 1.9 to 2.8% for temperature, reflecting the larger error in the opening frames, and 0.8 to 1.2% for von Mises stress. The autoencoder reconstructed the frames of unseen test conditions very closely indicating it was able to generalize to processing conditions beyond the conditions utilized for training.

**Table 2.** Reconstruction error of the autoencoder on the held-out cases, Relative $L_1$ (%), given as the mean and the standard deviation over the evaluated snapshots.

| **Case** | **Reconstruction error, Relative $L_1$ (%)** | | |
| --- | --- | --- | --- |
| | $\boldsymbol{T}$ (°C) | $\boldsymbol{\sigma_V}$ (MPa) | $\boldsymbol{\varepsilon_p}$ |
| **7.62 mm/min, 60 rpm** | 2.4 ± 2.8 | 2.9 ± 1.2 | 21.9 ± 12.7 |
| **10.16 mm/min, 80 rpm** | 2.6 ± 1.9 | 3.0 ± 0.8 | 20.0 ± 9.4 |

Figure 4(a) compares the reconstructed and the reference fields. Several snapshots from each of the two held-out cases were drawn at random. As seen, the temperature and von Mises stress reconstructed panels matched the reference panels closely, consistent with the errors reported in the Table 2, which amounted to approximately 1% and 1.3% of the range of each field. The free surface of the billet was reproduced with some smoothing, and the thermal gradient running from the die into the billet was found to be preserved.

On the other hand, the effective plastic strain recovered less accurately with Relative $L_1$ errors of about 20 and 22% for both cases with spread of 13 and 9% respectively. This reconstruction error reflected the statistics of the field rather than a shortcoming of the architecture. Effective plastic strain was concentrated in a narrow band adjacent to the die, so a limited number of cells carried most of the field information. A fixed size embedding distributes its capacity across the whole domain, so it resolves such a field less sharply, and the reconstructed peak strain accordingly fell short of the reference. The strain panels in Figure 4(a) show this directly, since the reconstructed strain field retained the position and the extent of the deformation zone but lost the granular texture within it and appeared smoother than the reference.

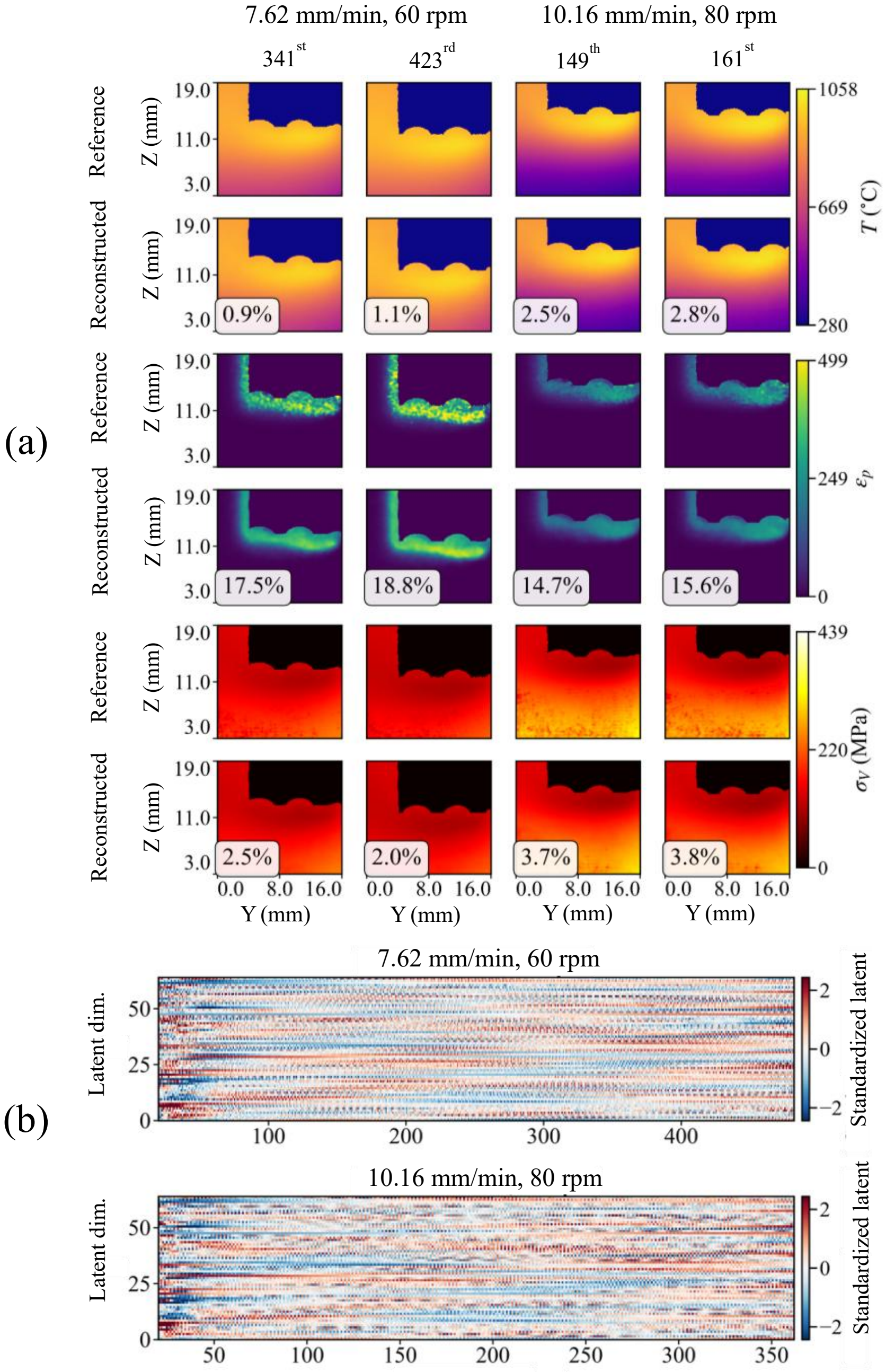

**Figure 4.** Latent representation on the two held-out cases. (a) Autoencoder reconstruction showing the reference above and the reconstruction below for each field, at snapshots drawn at random, with the boxed value giving the Relative $L_1$ error of that panel. (b) Standardized latent embeddings of the same cases, depicted as a heatmap, with the 64 latent dimensions plotted against the snapshot index.

Figure 4(b) shows the standardized latent embeddings of the two held-out cases as a heat map, with the 64 latent dimensions on the vertical axis and the snapshot index on the horizontal axis. All 64 dimensions carried structure, so the bottleneck was used in full rather than partially collapsed. Further, the embeddings varied rapidly through the initial transient and then changed gradually across the remainder of the trajectory.

## 3.2. Full auto-regressive rollout on unseen processing conditions

The trained transformer, outlined in Section 2.3.2, was supplied with the first twenty encoded frames (latent embeddings) of each held-out case together with the corresponding process parameters. A full auto-regressive rollout was then performed, in which the model was advanced using its own predictions alone, yielding 462 and 342 consecutive predictions for the conditions of 7.62 mm/min at 60 rpm and 10.16 mm/min at 80 rpm respectively.

### *3.2.1. Full field accuracy over the rollout*

Table 3 reports the relative $L_1$ error over the complete rollout. The temperature error was found to be 6.5 and 7.1% for the two cases and the von Mises stress error 5.7 and 6.8%, such that both fields were retained within approximately 7% across several hundred auto-regressive steps. The standard deviations about these means ranged from 2.2 to 5.7%. The effective plastic strain error was considerably larger at 34.5 and 36.9%.

**Table 3.** Auto-regressive rollout error on the held-out cases, Relative $L_1$ (%), given as the mean and the standard deviation over the predicted snapshots. The rollout was seeded on the first twenty encoded snapshots along with corresponding process parameters.

| **Case** | **Rollout, Relative $L_1$(%)** | | |
| --- | --- | --- | --- |
| | $\boldsymbol{T}$ (°C) | $\boldsymbol{\sigma_V}$ (MPa) | $\boldsymbol{\varepsilon_p}$ |
| **7.62 mm/min, 60 rpm** | 6.5 ± 5.7 | 5.7 ± 2.2 | 34.5 ± 16.3 |
| **10.16 mm/min, 80 rpm** | 7.1 ± 2.8 | 6.8 ± 2.7 | 36.9 ± 10.0 |

Figure 5 and 6 presents the predicted and reference fields at six snapshots selected at equal intervals, spanning from one fifth of the rollout to the final state. For each field the reference is shown in the upper row and the prediction in the lower row, with relative $L_1$ error of the corresponding panel.

Over the greater part of the rollout the predicted temperature and von Mises stress fields were found to be in close agreement with the reference. For the first case the temperature error decreased from 5.2% at snapshot 112 to 2.8% at snapshot 333 and remained at a comparable level thereafter, while the von Mises stress error was confined to the range 3.9 to 4.9%. A similar trend was observed for the second case at a marginally elevated level, with errors of 5.2 to 8.2% and 5.2 to 6.4% for the two fields respectively. The peak temperature was reproduced to within 30 to 50 °C across these snapshots, with the prediction consistently exceeding the reference by a small margin.

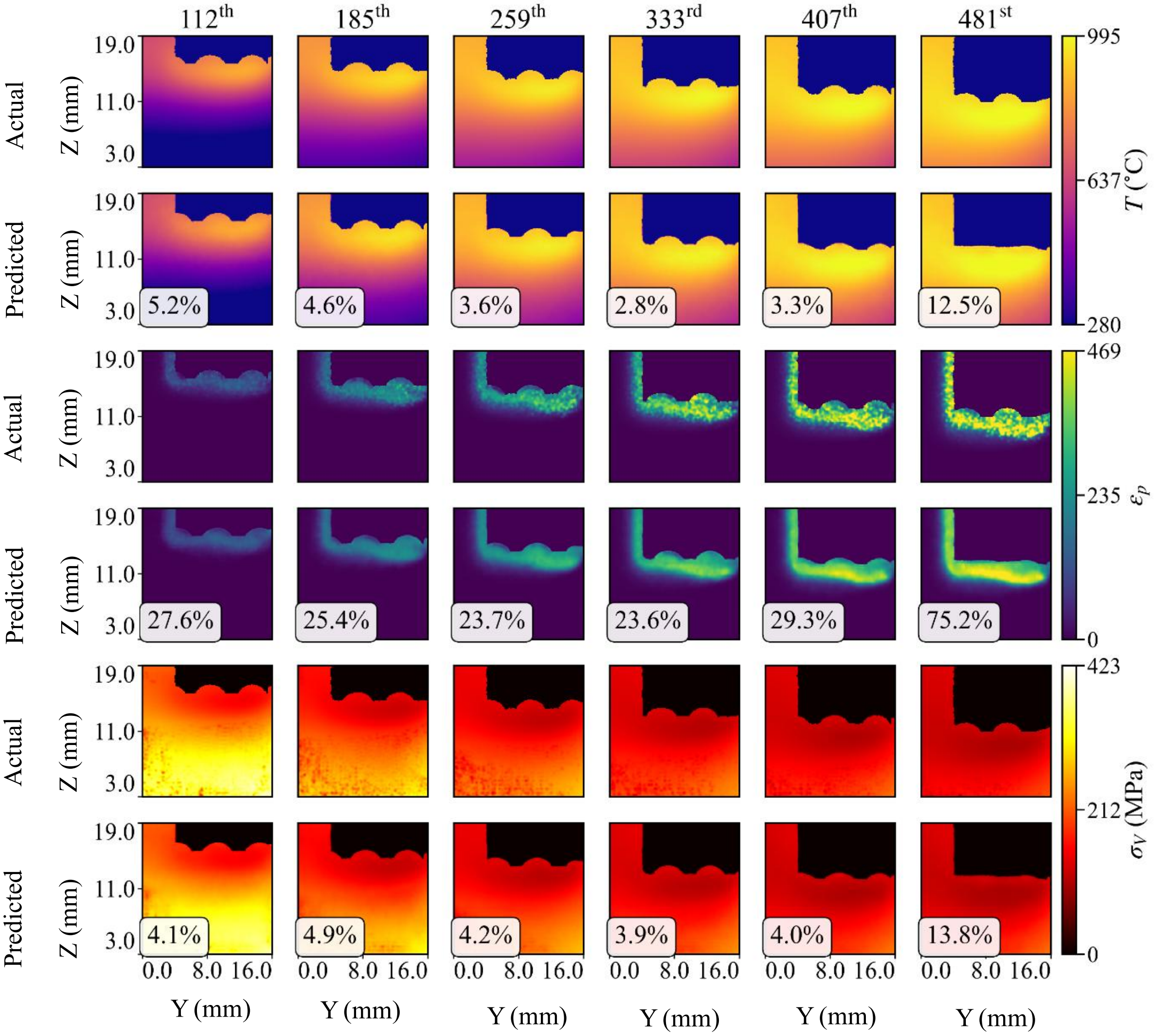

**Figure 5.** Predicted and reference fields at six snapshots of the auto-regressive rollout for 7.62 mm/min at 60 rpm. Rows give temperature, effective plastic strain and von Mises stress, each with the reference above the prediction. Column headings give the snapshot index, and the boxed value gives the Relative $L_1$ error of each predicted panel.

It is important to note that the material fraction of the grid decreased progressively as the material was extruded. This occurred because the grid was fixed in space, so cells vacated by the extruded material became empty and were assigned zero values. The model therefore learned the moving material boundary implicitly from the training data, without explicit interface treatment. The predicted fields were observed to reproduce this reduction closely over the greater part of the rollout, with some minor misalignment.

The effective plastic strain field exhibited a markedly different behavior. Its error remained within the range 24 to 29% throughout the greater part of the rollout for the first case and 30 to 37% for the second, exhibiting neither appreciable improvement nor degradation over several hundred successive steps. Examination of the panels indicates that the location and the spatial extent of the deformation zone were reproduced, whereas the granular pattern within it was not, which is consistent with the reconstruction behavior reported in the preceding section.

All three fields departed from these trends at the final snapshot of each case. The temperature error increased to 12.5 and 14.1%, the von Mises stress error to 13.8 and 18.4%, and the effective plastic strain error to 75.2 and 68.8%, such that all three fields degraded concurrently rather than independently.

This concurrent degradation coincided with a change in the predicted shape of the tooling-material interface, which became nearly planar towards the end of the rollout, whereas it remained non-planar throughout in the reference field. This may be attributed to the limited representation of the deepest die positions in the transformer training sequences, while the accumulation of error over the auto-regressive rollout could be a further contributing factor. The autoencoder largely preserved the interface shape when reconstructing the same reference states, which suggests that the spatial compression was not the main cause.

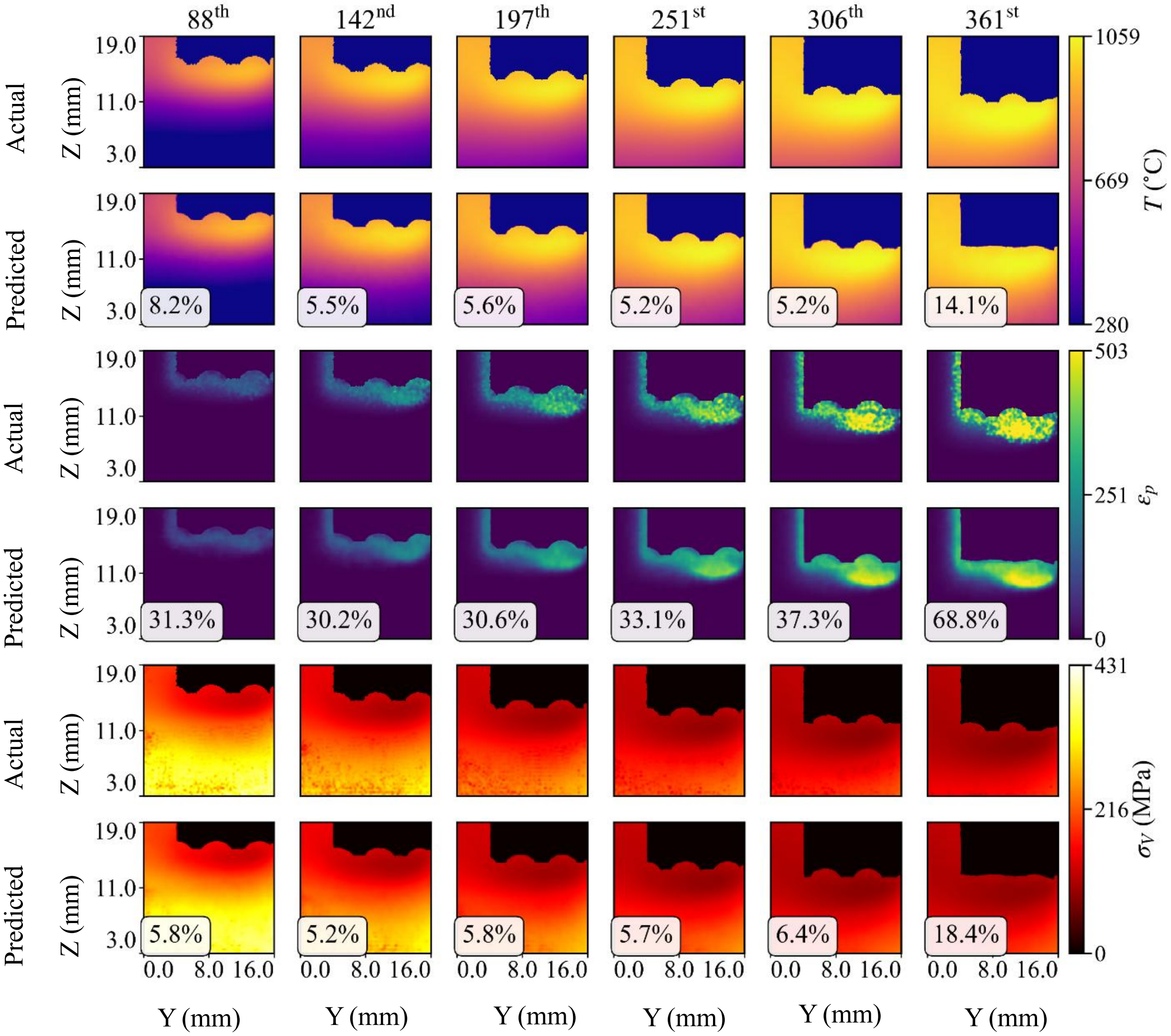

**Figure 6.** Predicted and reference fields at six snapshots of the auto-regressive rollout for 10.16 mm/min at 80 rpm. Rows give temperature, effective plastic strain and von Mises stress, each with the reference above the prediction. Column headings give the snapshot index, and the boxed value gives the relative $L_1$ error of each predicted panel.

The frame-by-frame evolution of the error is presented in Figure 7. The error curves were not monotonic, being elevated during the initial phase of the rollout, passing through a minimum in the middle and rising again towards the end. The elevated error in the initial stage may be attributed to a property of the relative measure rather than of the predictions, since the fields remained close to their initial values at that stage and the error was divided by a small quantity. The minimum through the mid-rollout corresponds to the period in which the fields were fully developed while the accumulated prediction error remained small, whereas the late rise may reflect the change in the predictive interface described above, together with the compounding of error over several successive steps.

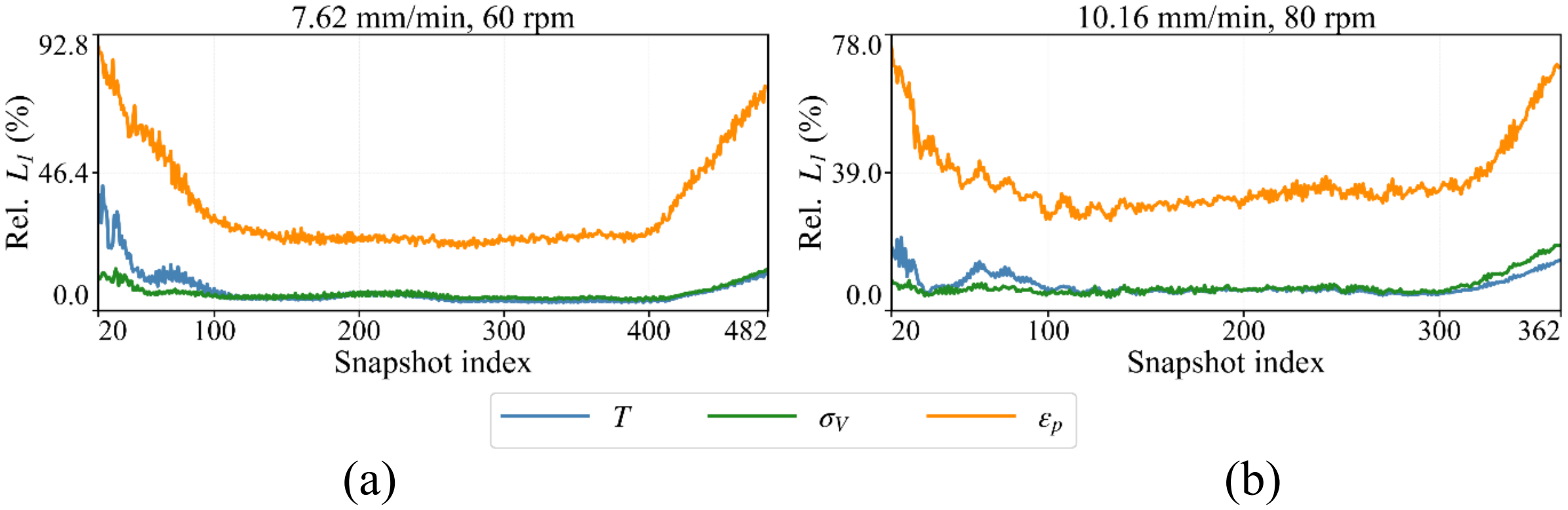

**Figure 7.** Relative $L_1$ error at each snapshot of the auto-regressive rollout for the two held-out conditions, 7.62 mm/min at 60 rpm and 10.16 mm/min at 80 rpm.

Comparison of Tables 2 and 3 permits the two contributions to the total error to be separated. Since no temporal model was involved in obtaining the reconstruction error of Table 2, those values represented the limit imposed by the compression itself, and no prediction could fall below them. For temperature and von Mises stress the rollout error exceeded the corresponding reconstruction error by a factor of approximately two to three, indicating that the time stepping rather than the compression was the dominant source of error for these fields. For effective plastic strain the reconstruction error accounted for between one half and two thirds of the total, and consequently the greater part of that error was present before any time stepping had occurred.

### *3.2.2. Evolution of material-averaged field values*

The preceding sub-section assessed the spatial agreement at individual snapshots, the quantities considered here describe the history of the process, obtained at each snapshot by averaging over the cells occupied by material. Figure 8 presents the material-averaged temperature, effective plastic strain and von Mises stress against the reference over the full rollout, with the shaded band denoting the seed frames.

At 10.16 mm/min and 80 rpm the temperature and von Mises stress were found to be in close agreement throughout. The material-averaged temperature followed the complete heating transient from ambient to approximately 950 °C, and the von Mises stress reproduced both the rise to the peak in the opening frames and the subsequently towards a steady value, remaining within approximately 4% of the reference on average. The peak was recovered in position as well as in magnitude, occurring within two snapshots of the reference. The effective plastic strain was underestimated from an early stage, however, departing from the reference within the first fifty frames and remaining approximately 15% below it for the greater part of the rollout.

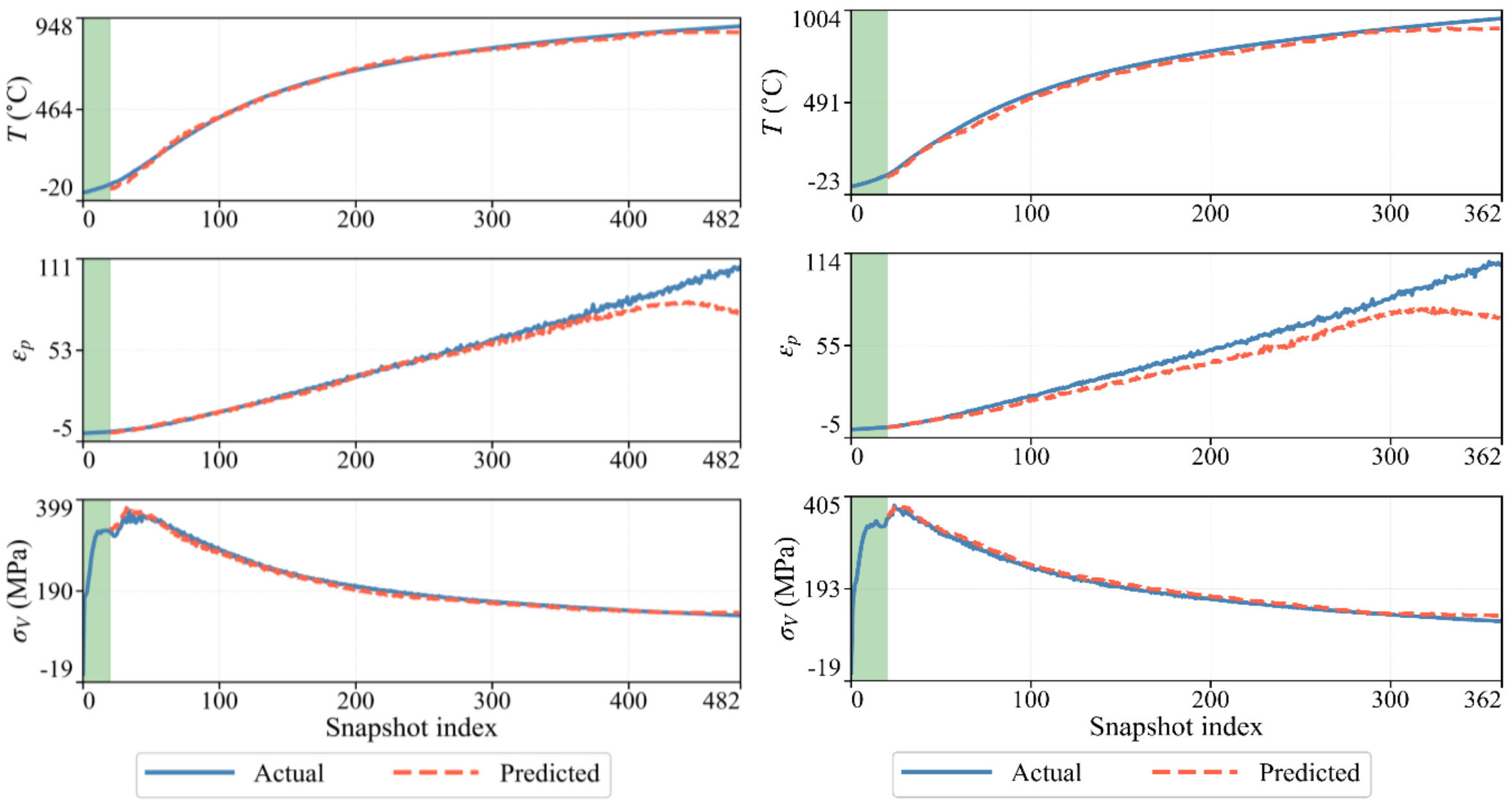

(a) (b)

**Figure 8.** Material-averaged temperature, effective plastic strain and von Mises stress over the auto-regressive rollout for the two held-out conditions, (a) 7.62 mm/min at 60 rpm and (b) 10.16 mm/min at 80 rpm. The shaded band marks the twenty seed states. Averages were taken over the material region at each snapshot**.**

At 7.62 mm/min and 60 rpm, which constituted the longer rollout, the agreement was closer. All three averaged quantities tracked the reference to within a few per cent for the greater part of the run, and the departure was confined to the final 50 frames. Within that interval the predicted effective plastic strain passed through a maximum and turned downward while the reference continued to accumulate, ending approximately a quarter below it. The temperature exhibited a milder form of the same behavior, falling slightly below the reference over the same interval, whereas the von Mises stress was essentially unaffected and continued to track the reference to the end of the run.

The averaged temperature and von Mises stress were therefore reproduced over the full rollout in both conditions, including the timing and magnitude of the stress peak, whereas the averaged strain was reliable only until the final stage of the longer rollout.

### *3.2.3. Point-probe histories within the material*

The agreement in the full field and material averaged filed values does not establish that the prediction is correct at specific locations, which is also the form in which a process is monitored experimentally. Field histories were therefore extracted at five radial points within the material, at Y = 0, 0.25R, 0.5R, 0.75R and R, all at Z = 9.0 mm, such fixed locations being available only because the states had been regularized onto a common grid. Figures 9, 10 and 11 compare the predicted and reference histories at each point for temperature, von Mises stress and effective plastic strain respectively, with the shaded band denoting the twenty-frame seed window

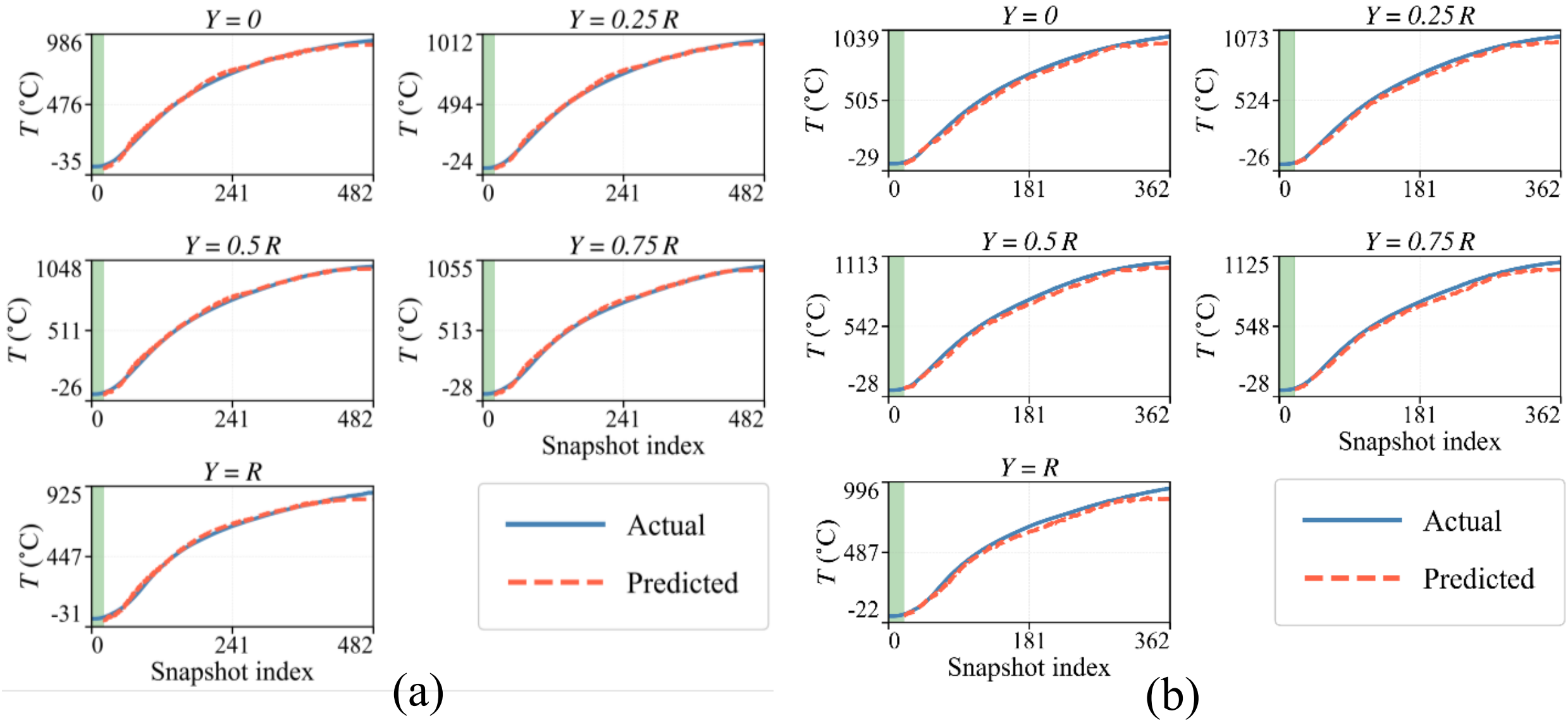

**Figure 9.** Temperature histories at five probe points on the plane $Z = 9$ mm for the two held-out conditions, (a) 7.62 mm/min at 60 rpm and (b) 10.16 mm/min at 80 rpm. The shaded band marks the twenty seed states, beyond which the prediction was auto regressive.

The temperature was reproduced closely at most points in both cases. The predicted curve followed the complete heating transient from ambient to approximately 1000 °C at the intermediate radii, with lower final values at the centerline and at the outer point, and the two curves were difficult to distinguish over the greater part of the duration. The prediction was found to fall slightly below the reference towards the end of the run at every station, most noticeably at the outer one, although the magnitude of that departure amounted to a few tens of degrees against a field approaching 1000 °C.

The von Mises stress followed the correct trend at most points, rising to a peak within the first fifty frames and decaying towards a steady value thereafter. Two systematic differences were observed. The reference curve carried a high-frequency fluctuation, most pronounced at the centerline and the inner points, which the prediction smoothed while preserving the underlying decay. The predicted stress also flattened over the closing frames at the intermediate stations, where the reference continued to decay slowly, such that the prediction terminated above the reference at every point. This behavior was present in both cases and was more pronounced in the shorter rollout.

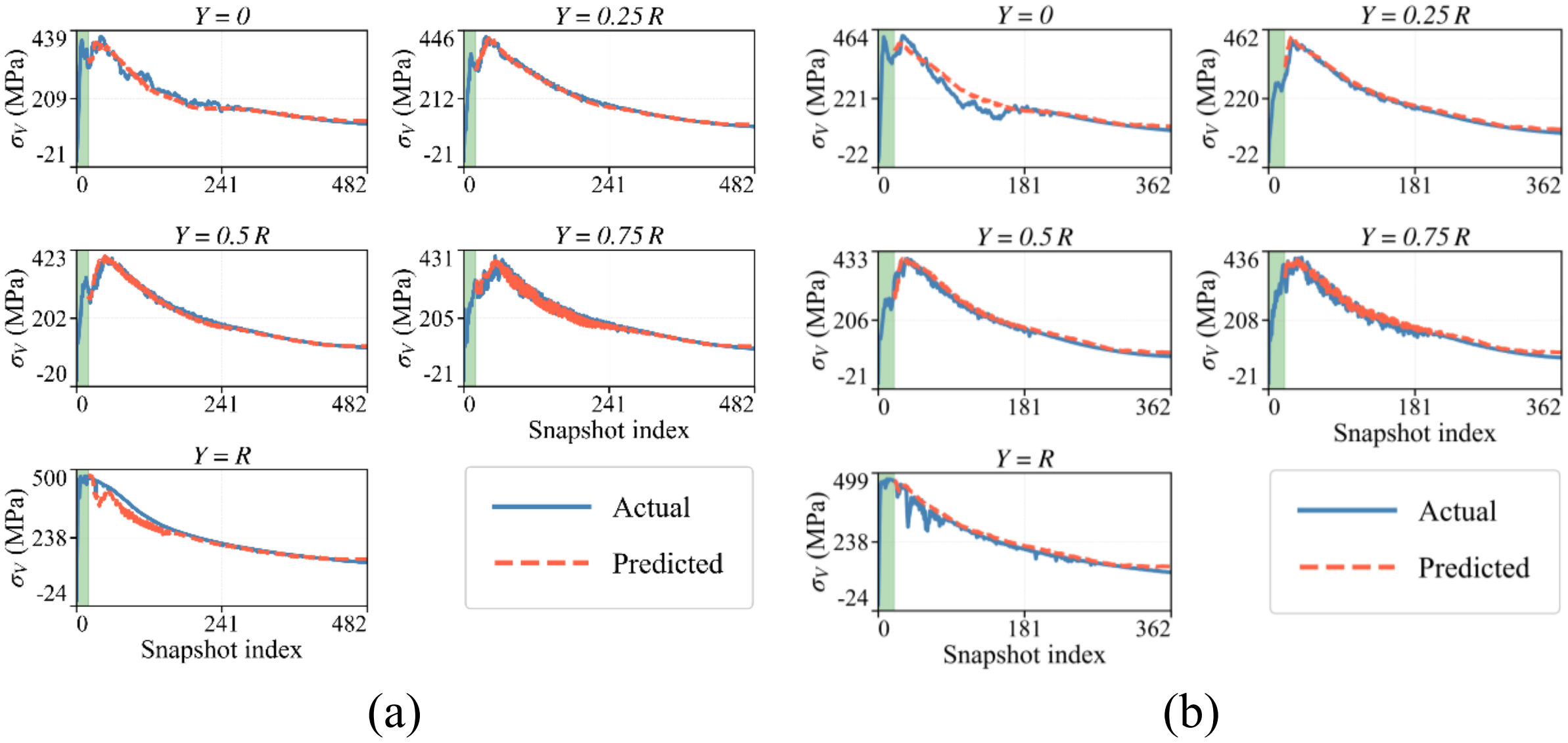

**Figure 10.** Von Mises stress at five probe points on the plane $Z = 9$ mm for the two held-out conditions, (a) 7.62 mm/min at 60 rpm and (b) 10.16 mm/min at 80 rpm. The shaded band marks the twenty seed states, beyond which the prediction was auto regressive.

The effective plastic strain exhibited the clearest disagreement, and the probe view separates two distinct failures that the aggregate measures combine. At the centerline the reference strain remained near zero for the greater part of the run and rose only in the closing frames, whereas the prediction produced an oscillatory signal of order one to three strain units from an early stage onwards. At every off-center point the opposite was observed, the model substantially underestimating the rapid late-stage accumulation. By the end of the run the predicted strain reached between approximately one tenth and one third of the reference at the intermediate radii, and at the outer points, where the reference values rose abruptly in the final frames, the prediction remained almost flat throughout.

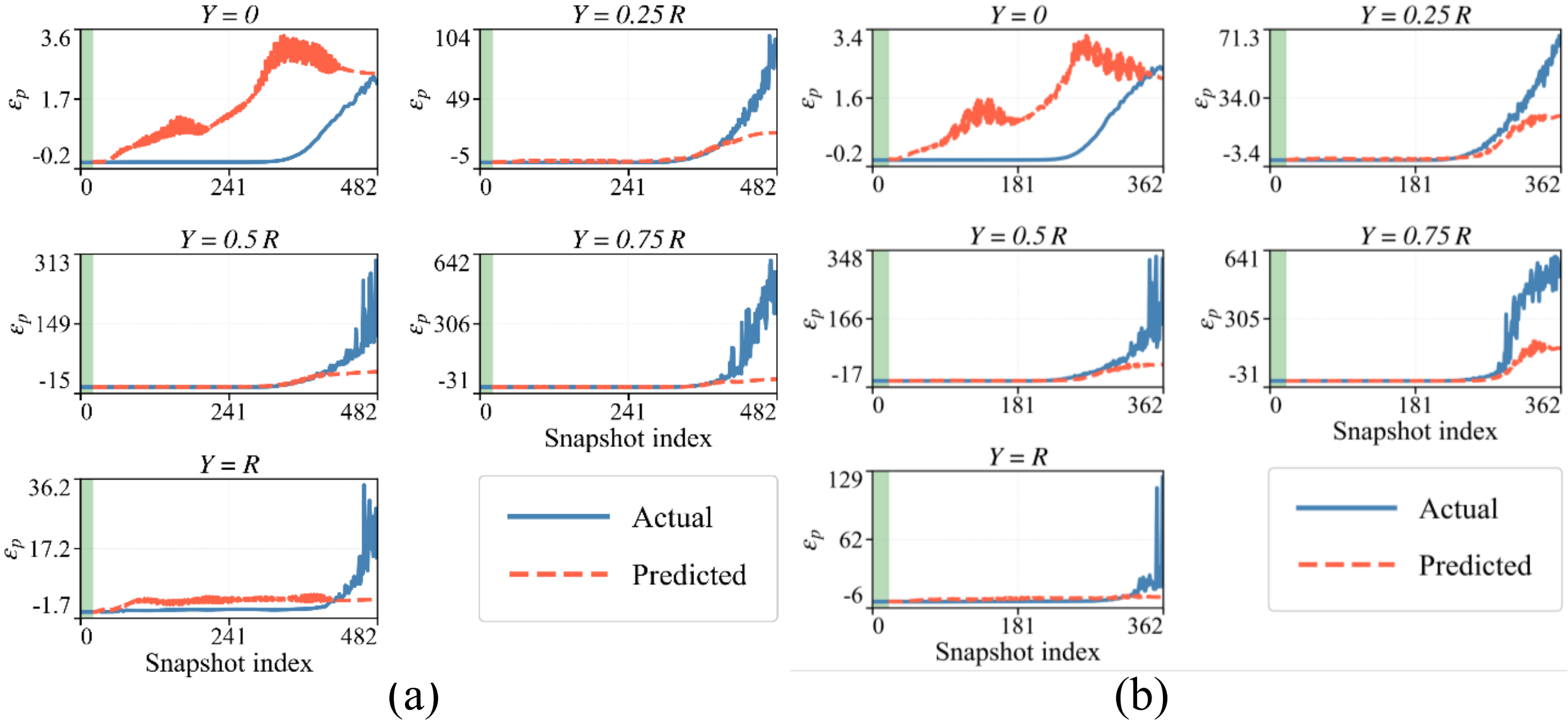

**Figure 11.** Effective plastic strain at five probe points on the plane $Z = 9$ mm for the two held-out conditions, (a) 7.62 mm/min at 60 rpm and (b) 10.16 mm/min at 80 rpm. The shaded band marks the twenty seed states, beyond which the prediction was auto regressive.

Taking together, these traces account for the aggregate strain error reported in Table 3. The error was not distributed evenly across the domain but was concentrated in the late rollout and at the radial positions at which strain accumulated most rapidly, while the centerline contributed a separate error of opposite sign and of much smaller magnitude.

## 3.3. Time-savings relative to the SPH solver

In this section the computational cost of the surrogate is quantified and compared against that of the SPH solver, since a reduction in time to solution is the practical motivation for the approach. The GPU-accelerated SPH simulations were conducted on PNNL’s HPC platform Deception, on a node with one AMD EPYC 7502 CPU and one NVIDIA H100 GPU. The inference of the surrogate was performed on a single workstation with an Intel Core Ultra 7 165H processor, 16 physical cores at a maximum clock of 3.8 GHz and 32 GB of memory, using 16 CPU threads and no accelerator, the model being supplied with twenty initial states and the two process parameters.

As seen in Table 4, the SPH solver took about 138.0 s for each state of the condition at 7.62 mm/min and 60 rpm and 137.8 s for that at 10.16 mm/min and 80 rpm. The surrogate, on the other hand, advanced the latent embedding by one step and reconstructed the three fields in approximately 37.2 and 31.1 ms for the same two cases respectively. A complete case was thereby obtained with the surrogate in 50.3 and 50.1 min, taking into consideration the time required to generate the twenty initial states and to interpolate them onto the grid, against 19 h 10 min and 14 h 21 min for the solver.

**Table 4.** Wall-clock cost, per state and for a complete case, of the SPH solver and of the proposed surrogate for the two held-out conditions. The surrogate total includes the twenty initial states generated by the solver and their interpolation onto the grid, and the savings and speed-up were calculated from the totals.

| **Case** | **SPH solver (GPU)** | | **Proposed surrogate (CPU)** | | **% Time savings** | **Speed up factor** |
| --- | --- | --- | --- | --- | --- | --- |
| | Per state | Total | Per state | Total | | |
| 7.62 mm/min, 60 rpm | 138.0s | 19 hrs 10 mins | 0.0372 s | 50.3 min | 95.6 % | 22.9 |
| 10.16 mm/min, 80 rpm | 137.8s | 14 hrs 21 mins | 0.0311 s | 50.1 min | 94.2 % | 17.2 |

This corresponded to time savings of 95.6 and 94.2 per cent of the time to solution, or speed-up factors of 22.9 and 17.2, and in absolute terms 18.3 and 13.5 hrs. were saved for each condition. The cost of the surrogate was dominated by the generation of the initial seed frames, since the twenty seed states were produced by the solver and accounted for 2760 and 2756 s of those totals, whereas their interpolation onto the grid took approximately 4 min and the rollout that completed each case took only 17.9 and 11.0 s.

The saving realized for a complete case was therefore governed by the length of the transient that the solver was required to supply rather than by the speed of the surrogate. The predictor itself placed no demand on specialized hardware, so that once the seed was available a complete case was generated without the use of an accelerator or of the HPC platform on which the solver was run.

# 4. Conclusion

A transformer-based surrogate was developed to accelerate SPH simulation of friction extrusion. Twelve simulations of 14YWT oxide dispersion strengthened steel were performed across feed rate and tool rotation speed, the particle output was interpolated onto a fixed Eulerian grid, a convolutional autoencoder was trained to represent each state as a compact embedding, and a transformer decoder conditioned on the two process parameters was trained to advance that embedding in time. Seeded on twenty states from the solver, the model generated the remainder of a run from its own predictions.

On the two held out conditions the temperature error over the rollout was $6.5 \pm 5.7$ and $7.1 \pm 2.8$ per cent and the von Mises stress error $5.7 \pm 2.2$ and $6.8 \pm 2.7$ per cent. The material-averaged histories of both fields followed the reference through the heating transient and the approach to a steady value, and at five radial probe points they tracked the reference over the greater part of each run, the temperature falling a few tens of degrees below it towards the end and the stress smoothing the fluctuation that the reference carried. The effective plastic strain was less well reproduced, at $34.5 \pm 16.3$ and $36.9 \pm 10.0$ per cent. Comparison of the predicted and reference fields indicated that the position and extent of the deformation zone were followed while its magnitude was underestimated, so the agreement was qualitative rather than quantitative. The material-averaged strain departed from the reference early and remained below it, and at the probe points two distinct departures were observed, an oscillatory signal at the centerline where the reference remained near zero, and an underestimate of the rapid late accumulation at every off-center point, the predicted strain reaching between one tenth and one third of the reference at the intermediate radii by the end of the run.

The surrogate achieved time savings of 95.6 and 94.2 per cent against the GPU-accelerated solver for the two conditions, a speed-up of 22.9 and 17.2 times and an absolute saving of 18.3 and 13.5 h, and the rollout placed no demand on specialized hardware. The saving was governed by the seed rather than by the predictor, since the twenty initial states had to be produced by the solver and accounted for almost the whole of the remaining cost. Taken across conditions, the approach is therefore suited to the exploration of a process window rather than to a single run.

In future studies this could be extended in several directions. Strategies to improve the embedding, including the incorporation of physical bias into the latent space, would raise the accuracy attainable for the deformation field. A representation that accepts the geometry as an input, rather than a grid fixed to one configuration, would allow a single surrogate to span tooling configurations, and since friction extrusion shares its governing mechanism with friction stir processing, friction stir welding and additive friction stir deposition, a surrogate conditioned on geometry and process parameters together offers a route to a generalized architecture for solid-phase processing. Validation against measured temperature and strain would establish the accuracy of the combined solver and surrogate rather than of the surrogate alone, and an estimate of predictive uncertainty would indicate when a rollout has ceased to be reliable.

# Acknowledgement

The research presented here was supported by the U.S. Department of Energy (DOE) Office of Nuclear Energy’s Innovative Nuclear Materials program (INM) under Advanced Fuels Campaign.

This work was conducted at Pacific Northwest National Laboratory, which is operated by Battelle for DOE under Contract No. DE-AC05-76RL01830.

## Author Contributions

Conceptualization: SAS, LL, AS. Methodology: SAS, LL, AS. Data curation: LL, XT, SAS. Formal analysis: SAS, LL, AS. Investigation: SAS, LL, AS. Visualization: SAS, LL, XT, AS. Writing – original draft: SAS, LL. Writing – review & editing: SAS, LL, AS. Supervision: AS. Project administration: AS. Funding acquisition: AS.

## Declaration of Competing Interests

The authors declare no competing interest.

## Data Availability

The datasets, code, and trained models generated and/or analyzed during the current study are not publicly available, as they form part of an ongoing study. Requests for access to the data, code, or trained models should be directed to Dr. Ayoub Soulami at ayoub.soulami@pnnl.gov.

## References

[1] J. J. Monaghan, “Smoothed particle hydrodynamics,” *Rep. Prog. Phys.*, vol. 68, no. 8, p. 1703, Jul. 2005, doi: 10.1088/0034-4885/68/8/R01.

[2] M. B. Liu and G. R. Liu, “Smoothed Particle Hydrodynamics (SPH): an Overview and Recent Developments,” *Arch Computat Methods Eng*, vol. 17, no. 1, pp. 25–76, Mar. 2010, doi: 10.1007/s11831-010-9040-7.

[3] L. Li, V. Gupta, X. Li, A. P. Reynolds, G. Grant, and A. Soulami, “Meshfree simulation and experimental validation of extreme thermomechanical conditions in friction stir extrusion,” *Comp. Part. Mech.*, vol. 9, no. 4, pp. 789–809, Jul. 2022, doi: 10.1007/s40571-021-00445-7.

[4] L. Li *et al.*, “Meshfree simulation and prediction of recrystallized grain size in friction stir processed 316L stainless steel,” *Journal of Materials Processing Technology*, vol. 337, p. 118751, Mar. 2025, doi: 10.1016/j.jmatprotec.2025.118751.

[5] S. Hwang, J. Pan, and L.-S. Fan, “A machine learning-based interaction force model for non-spherical and irregular particles in low Reynolds number incompressible flows,” *Powder Technology*, vol. 392, pp. 632–638, Nov. 2021, doi: 10.1016/j.powtec.2021.07.050.

[6] X. Dong, D. Nieto Simavilla, J. Ouyang, X. Wang, and M. Ellero, “A GENERIC-guided active learning SPH method for viscoelastic fluids using Gaussian process regression,” *Journal of Computational Physics*, vol. 557, p. 114837, Jul. 2026, doi: 10.1016/j.jcp.2026.114837.

[7] L. D. de Carvalho Augusto, E. T. Bacalhau, and H. P. A. Souto, “Data-driven kernel selection in Smoothed Particle Hydrodynamics using machine learning: automated

hyperparameter optimization for heat conduction problems,” *Engineering with Computers*, vol. 42, no. 4, p. 115, Jun. 2026, doi: 10.1007/s00366-026-02354-w.

[8] M. Woodward *et al.*, “Physics-informed machine learning with smoothed particle hydrodynamics: Hierarchy of reduced Lagrangian models of turbulence,” *Phys. Rev. Fluids*, vol. 8, no. 5, p. 054602, May 2023, doi: 10.1103/PhysRevFluids.8.054602.

[9] E. Amato, V. Zago, and C. D. Negro, “A physically consistent AI-based SPH emulator for computational fluid dynamics,” *Nonlinear Engineering*, vol. 13, no. 1, Jan. 2024, doi: 10.1515/nleng-2022-0359.

[10] H. Wessels, C. Weißenfels, and P. Wriggers, “The neural particle method – An updated Lagrangian physics informed neural network for computational fluid dynamics,” *Computer Methods in Applied Mechanics and Engineering*, vol. 368, p. 113127, Aug. 2020, doi: 10.1016/j.cma.2020.113127.

[11] R. Winchenbach and N. Thuerey, “diffSPH: Differentiable smoothed particle hydrodynamics for hybrid machine learning solutions in fluid mechanics,” *Journal of Computational Physics*, vol. 555, p. 114769, Jun. 2026, doi: 10.1016/j.jcp.2026.114769.

[12] Y. Choi and K. Kumar, “Graph Neural Network-based surrogate model for granular flows,” *Computers and Geotechnics*, vol. 166, p. 106015, Feb. 2024, doi: 10.1016/j.compgeo.2023.106015.

[13] F. Lanteri and M. Cremonesi, “A mesh-based Graph Neural Network approach for surrogate modeling of Lagrangian free surface fluid flows,” *Computers & Fluids*, vol. 301, p. 106773, Oct. 2025, doi: 10.1016/j.compfluid.2025.106773.

[14] N. Wang, S. Zheng, Y. Chen, H. Zhao, and Z. Fang, “FluidFormer : Transformer with continuous convolution for particle-based fluid simulation,” *Neural Networks*, vol. 198, p. 108631, Jun. 2026, doi: 10.1016/j.neunet.2026.108631.

[15] A. P. Toshev, J. A. Erbesdobler, N. A. Adams, and J. Brandstetter, “Neural SPH: Improved Neural Modeling of Lagrangian Fluid Dynamics,” Jul. 07, 2024, *arXiv*: arXiv:2402.06275. doi: 10.48550/arXiv.2402.06275.

[16] S. Verma *et al.*, “Machine learning application for evaluating the friction stir processing behavior of dissimilar aluminium alloys joint,” *Proceedings of the Institution of Mechanical Engineers, Part L: Journal of Materials: Design and Applications*, vol. 236, no. 3, pp. 633–646, Mar. 2022, doi: 10.1177/14644207211053123.

[17] P. Luesak *et al.*, “Machine learning-based prediction of friction stir welding parameters for optimized tensile strength in aluminum alloys,” *Int J Interact Des Manuf*, vol. 20, no. 4, pp. 1963–1995, Apr. 2026, doi: 10.1007/s12008-025-02433-0.

[18] T. Shi, J. Wu, M. Ma, E. Charles, and T. Schmitz, “AFSD-Nets: A Physics-Informed Machine Learning Model for Predicting the Temperature Evolution During Additive Friction Stir Deposition,” *J. Manuf. Sci. Eng*, vol. 146, no. 081003, Apr. 2024, doi: 10.1115/1.4065178.

[19] Y. Zhu, X. Wu, N. Gotawala, D. M. Higdon, and H. Z. Yu, “Thermal prediction of additive friction stir deposition through Bayesian learning- enabled explainable artificial intelligence,” *Journal of Manufacturing Systems*, vol. 72, pp. 1–15, Feb. 2024, doi: 10.1016/j.jmsy.2023.10.015.

[20] E. King, Y. Li, S. Hu, and E. Machorro, “Physics-informed machine-learning model of temperature evolution under solid phase processes,” *Comput Mech*, vol. 72, no. 1, pp. 125–136, Jul. 2023, doi: 10.1007/s00466-023-02289-9.

[21] A. Mishra, “Atomistic Simulation Guided Convolutional Neural Networks for Thermal Modeling of Friction Stir Welding,” Dec. 15, 2025, *arXiv*: arXiv:2512.21344. doi: 10.48550/arXiv.2512.21344.

[22] X. Cao, K. Fraser, Z. Song, C. Drummond, and H. Huang, “Machine learning and reduced order computation of a friction stir welding model,” *Journal of Computational Physics*, vol. 454, p. 110863, Apr. 2022, doi: 10.1016/j.jcp.2021.110863.

[23] S. A. Shaikh, K. Balusu, and A. Soulami, “A machine learning approach to generate residual stress distributions using sparse characterization data in friction-stir processed parts,” *Int J Adv Manuf Technol*, vol. 145, no. 1, pp. 407–423, Jul. 2026, doi: 10.1007/s00170-026-18243-x.

[24] N. Geneva and N. Zabaras, “Transformers for modeling physical systems,” *Neural Networks*, vol. 146, pp. 272–289, Feb. 2022, doi: 10.1016/j.neunet.2021.11.022.

[25] R. Maulik, B. Lusch, and P. Balaprakash, “Reduced-order modeling of advection-dominated systems with recurrent neural networks and convolutional autoencoders,” *Physics of Fluids*, vol. 33, no. 3, p. 037106, Mar. 2021, doi: 10.1063/5.0039986.

[26] A. Solera-Rico *et al.*, “β-Variational autoencoders and transformers for reduced-order modelling of fluid flows,” *Nat Commun*, vol. 15, no. 1, p. 1361, Feb. 2024, doi: 10.1038/s41467-024-45578-4.

[27] P. Fernandez-Zelaia, S. N. Dryepondt, A. K. Ziabari, and M. M. Kirka, “Self-supervised learning of spatiotemporal thermal signatures in additive manufacturing using reduced order physics models and transformers,” *Computational Materials Science*, vol. 232, p. 112603, Jan. 2024, doi: 10.1016/j.commatsci.2023.112603.

[28] Z. Gao, C. Zhu, Y. Shu, and C. Wang, “Exploring time-series transformers for spatio-temporal prediction of microstructural evolution of polycrystalline grain,” *Materials Today Communications*, vol. 40, p. 109477, Aug. 2024, doi: 10.1016/j.mtcomm.2024.109477.

[29] K. Hirashima *et al.*, “ASURA-FDPS-ML: Star-by-star Galaxy Simulations Accelerated by Surrogate Modeling for Supernova Feedback,” *ApJ*, vol. 987, no. 1, p. 86, Jul. 2025, doi: 10.3847/1538-4357/add689.

[30] M. Manav *et al.*, “MeltpoolINR: predicting temperature field, melt pool geometry and their rate of change in laser powder bed fusion,” *J Intell Manuf*, vol. 37, no. 8, pp. 3463–3480, Aug. 2026, doi: 10.1007/s10845-025-02692-4.

[31] V. Oommen, K. Shukla, S. Desai, R. Dingreville, and G. E. Karniadakis, “Rethinking materials simulations: Blending direct numerical simulations with neural operators,” Dec. 08, 2023, *arXiv*: arXiv:2312.05410. doi: 10.48550/arXiv.2312.05410.

[32] C. Bonneville *et al.*, “Accelerating phase field simulations through a hybrid adaptive Fourier neural operator with U-net backbone,” *npj Comput Mater*, vol. 11, no. 1, p. 14, Jan. 2025, doi: 10.1038/s41524-024-01488-z.

[33] H. Schmidt and J. Hattel, “A local model for the thermomechanical conditions in friction stir welding,” *Modelling Simul. Mater. Sci. Eng.*, vol. 13, no. 1, p. 77, Dec. 2004, doi: 10.1088/0965-0393/13/1/006.

[34] L. Li *et al.*, “A dislocation density-based meshfree computational framework for solid phase processing,” *International Journal of Mechanical Sciences*, vol. 267, p. 108962, Apr. 2024, doi: 10.1016/j.ijmecsci.2024.108962.

[35] L. Li *et al.*, “Analysis of contact conditions and microstructure evolution in shear assisted processing and extrusion using smoothed particle hydrodynamics method,” *Materials & Design*, vol. 221, Art. no. PNNL-SA-173428, Aug. 2022, doi: 10.1016/j.matdes.2022.111010.

[36] “Material flow and thermomechanical conditions during co-extrusion of cladded high-entropy alloy tubing via shear assisted processing and extrusion (ShAPE) | The International Journal of Advanced Manufacturing Technology | Springer Nature Link.” Accessed: Nov. 12, 2026. [Online]. Available: https://link.springer.com/article/10.1007/s00170-025-17266-0

[37] G. R. Johnson and W. H. Cook, “Fracture characteristics of three metals subjected to various strains, strain rates, temperatures and pressures,” *Engineering Fracture Mechanics*, vol. 21, no. 1, pp. 31–48, Jan. 1985, doi: 10.1016/0013-7944(85)90052-9.

[38] “Special Metals | Home.” Accessed: Nov. 12, 2026. [Online]. Available: https://www.specialmetals.com/

[39] J. Ahrens, B. Geveci, and C. Law, “ParaView: An End-User Tool for Large-Data Visualization,” in *Visualization Handbook*, Elsevier, 2005, pp. 717–731. doi: 10.1016/B978-012387582-2/50038-1.

[40] A. Vaswani *et al.*, “Attention Is All You Need,” Aug. 02, 2023, *arXiv*: arXiv:1706.03762. doi: 10.48550/arXiv.1706.03762.

[41] G. Kohl, L.-W. Chen, and N. Thuerey, “Benchmarking Autoregressive Conditional Diffusion Models for Turbulent Flow Simulation,” Dec. 11, 2024, *arXiv*: arXiv:2309.01745. doi: 10.48550/arXiv.2309.01745.

[42] J. Brandstetter, D. Worrall, and M. Welling, “Message Passing Neural PDE Solvers,” Mar. 20, 2023, *arXiv*: arXiv:2202.03376. doi: 10.48550/arXiv.2202.03376.

[43] S. Bengio, O. Vinyals, N. Jaitly, and N. Shazeer, “Scheduled Sampling for Sequence Prediction with Recurrent Neural Networks,” Sep. 23, 2015, *arXiv*: arXiv:1506.03099. doi: 10.48550/arXiv.1506.03099.